\documentclass[conference,a4paper]{IEEEtran}
\usepackage[T1]{fontenc} \usepackage{amsmath} \usepackage{amssymb}
\usepackage{dsfont}
\usepackage[inline]{enumitem} \usepackage{amsthm} \usepackage{siunitx}
\DeclareSIUnit[quantity-product = {}]{\percent}{\%} \usepackage{booktabs}
\usepackage{graphicx}
\usepackage{multirow}
\usepackage[protrusion=false,expansion=false,tracking=false,kerning=false,spacing=false]{microtype}
\usepackage{cite}
\usepackage{xcolor} \usepackage{soul} \usepackage[hidelinks]{hyperref}
\graphicspath{{figures/}{../dn_network_foundations/figures/}}
\newcommand{\Rset}{\mathbb{R}}

\newcommand{\Pop}{\mathbb{P}}
\newcommand{\Nn}{\mathcal{N}}
\newcommand{\norm}[1]{\left\lVert #1 \right\rVert}
\newcommand{\abs}[1]{\left\lvert #1 \right\rvert}
\newcommand{\xv}{\mathbf{x}}
\newcommand{\yv}{\mathbf{y}}
\newcommand{\wv}{\mathbf{w}}
\newcommand{\uv}{\mathbf{u}}
\newcommand{\rv}{\mathbf{r}}
\newcommand{\Wm}{W}
\newcommand{\Dm}{D}
\newcommand{\Jm}{J}
\newcommand{\Idm}{I}
\newcommand{\Ic}{I_{\mathrm{c}}}
\newcommand{\Is}{I_{\mathrm{s}}}
\newcommand{\Ii}{I_{\mathrm{i}}}

\newcommand{\ahat}{\hat{a}}
\newcommand{\av}{\mathbf{a}}
\newcommand{\ahatv}{\hat{\mathbf{a}}}
  \newtheorem{theorem}{Theorem}
\newtheorem{proposition}{Proposition}

\title{\textls[-51]{Same Weights, Different Dynamics: From an Ergodic Model with
Descending Neurons to Its Spiking Realization}}

\author{\IEEEauthorblockN{Bogdan Udrea}
\IEEEauthorblockA{VisSidus Technologies, Inc.\\
Kihei, HI, USA\\
bogdan.udrea@vissidus.com}
\and
\IEEEauthorblockN{Minda Myers}
\IEEEauthorblockA{Independent Researcher\\
mxminda@gmail.com}
\and
\IEEEauthorblockN{Tetiana Grinberg}
\IEEEauthorblockA{Symbiokinetics Inc.\\
tanya@symbiokinetics.com}
\and
\IEEEauthorblockN{Kevin Schmidt}
\IEEEauthorblockA{Mind Guild\\
kevin.daniel.schmidt@gmail.com}}

\begin{document}
\bstctlcite{mcsoc2027:BSTcontrol}
\maketitle

\begin{abstract}
In the five-unit descending neuron network of Gattuso et al. for the walking
fruit fly, baseline walking before the presentation of an attractive odor and
local search after odor loss correspond to two values of the contralateral
inhibition. Their analysis is extended from the linearization at the origin to
fixed points away from it, and from infinitesimal noise to the process noise of
their simulations. For their network, called the reference model, the fixed
points are found, uniform ergodicity under a constant input is proved, and the
rate of convergence is measured. The same analysis is applied to 20 instances of
its Neural Engineering Framework (NEF) realization.  Between 8 and 208 fixed
points are found in each instance, against at most 9 in the reference model. The
existence, local uniqueness, and stability of each are proved with interval
arithmetic. At the baseline value the NEF realization spends a median
\SI{81}{\percent} of the time at fixed points unique to it, mostly asymmetric,
whereas the reference model has stable asymmetric fixed points only at deeper
contralateral inhibition. Its coupling distance decays \SI{27}{\percent} to
\SI{37}{\percent} faster than that of the reference model, to a floor set by the
spike noise. The two systems have the same connection weights, yet they differ
in the fixed points, the time spent at each, and the rate of convergence. For
guaranteed safe artificial intelligence, these three properties are the terms of
a safety specification.  For whole-brain emulation, their comparison is a
necessary step in verifying an emulation.  \end{abstract}


\section{Introduction}
\label{sec:intro}

In the fruit fly, the Descending Neurons (DNs) receive synaptic inputs in the
brain, send their axons through the neck, and make synaptic outputs in the
ventral nerve cord~\cite[p.~2]{simpson2024}, \cite[p.~2]{namiki2018}, the
counterpart of the spinal cord in vertebrates.
The brain of a female fruit fly contains \num{139255} neurons, of which
\num{1303} are DNs~\cite[p.~140]{schlegel2024}, and the brain of a male contains
about \num{144000}, of which \num{1314} are DNs~\cite[Fig.~1B and~1G,
p.~5506]{berg2026}. The DNs are therefore about \SI{1}{\percent} of the neurons
of the brain in either sex, a small, anatomically defined population that links
the brain with the premotor circuits of the ventral nerve
cord~\cite[p.~2]{cheong2024}.
Gattuso et al.~\cite{gattuso2025} model the DNs that set the ground speed and
the angular rate of the walking fly as five networked units, each an abstraction
of a population of DNs and with a unique locomotor
function~\cite[p.~8]{gattuso2025}. This network is called the reference model
throughout the paper. They show that the locomotor statistics of the network
agree with those measured in the laboratory on walking flies before, during, and
after an encounter with an attractive odor. Two bilateral pairs of units
represent populations that produce movement. While active, the stop unit
inhibits the other four units and suppresses forward movement and
turning~\cite[Fig.~3A and~3B, p.~5]{gattuso2025}.
The units are connected by self-excitation, by mutual inhibition between
the stop unit and the movement-producing units, and by contralateral inhibition
between the left pair and the right pair.  The activity of each unit is bounded
by its sigmoid activation function, and each unit is driven by its own Gaussian
noise. Baseline walking, prior to odor presentation, and the local search that
follows the loss of the odor correspond to two values of a single parameter of
the network, the
contralateral inhibition. Gattuso et al.~\cite[p.~6 and SI Appendix,
p.~19]{gattuso2025} account for the change of behavior by linearizing the
network at the origin, the state of zero activity in every unit, under the
assumption that the noise is infinitesimal. The activity of each unit is fed
back to its own pre-activation through the self-excitation. Gattuso et al. set
the self-excitation at the transition from stable to unstable behavior of the
antisymmetric subsystem so that the gain of this loop is one. The stability of
the antisymmetric subsystem then depends on the contralateral inhibition alone,
and the subsystem is slightly unstable at both values of the inhibition that
they analyze.
In their simulations, noise of unit variance drives each unit of the reference
model. The attractors of the network are its stable states in the absence of
noise, and at each attractor the pre-activations of the units, i.e., the
inputs of their activation functions, have magnitudes between $2.05$ and
$4.62$. The standard deviation of the noise is between a fifth and a half of
these magnitudes. The network is therefore a
noise-driven stochastic system, and its long-run behavior is approximated by a
linearization under infinitesimal noise only near the origin.

\subsubsection{Related Research}
In the reference model a change in the value of the contralateral inhibition
switches the network from baseline walking to local search. Gattuso et al.
identify a candidate for this inhibition in the fly, a population of neurons of
the lateral accessory lobe that cross the midline and are predicted to be
inhibitory~\cite[p.~6]{gattuso2025}. Activation of these neurons lowers the
ground speed and raises the angular velocity, as observed during local
search, and silencing them has no significant effect on walking in the absence
of odor.  Rayshubskiy et al.~\cite[pp.~7 and~14]{rayshubskiy2024} show that the
turning velocity of the fly follows the difference between the firing rates of
the right and the left copy of a steering DN, and that the inputs to this DN are
organized to excite one copy while inhibiting the other. Westeinde et
al.~\cite[p.~821]{westeinde2024} report cells of the central complex that
increase the rotation of the fly and decrease its forward velocity. In these
studies the inhibition between the two sides is supplied by neurons whose
activity varies in time, whereas the contralateral inhibition of the reference
model is a constant.

Maesani et al.~\cite[pp.~1 and~6]{maesani2015} reproduce the locomotor bouts of
sensory-deprived fruit flies, and the time course of odor-evoked walking, with
network models of up to five neurons driven by Gaussian noise, in which the
neural activity escapes stable equilibria. A similar escape from the attractors
of the reference model is measured in Section~\ref{sec:ergodic}. Recanatesi et
al.~\cite[Summary and p.~147]{recanatesi2022} explain the variable timing of
action sequences in rats by transitions between metastable attractors, driven by
fluctuations aligned with one direction. When each neuron is driven by
independent noise, their high-dimensional network model fails to make these
transitions.
Hancock et al.~\cite{hancock2025} call a system multistable when two or more
stable attractors exist~\cite[Glossary]{hancock2025}. They distinguish it from
metastability, in which the state dwells near saddles and leaves each
saddle by the dynamics alone, while in a multistable system the
state leaves an attractor only under noise~\cite[p.~3]{hancock2025}.

Contraction analysis has been applied to recurrent neural networks through the
logarithmic norm by Kozachkov et al.~\cite{kozachkov2020}, and ergodicity and
stationary densities have been proved for networks of nonlinear Poisson
neurons by Borovkov et al.~\cite{borovkov2012}.

\subsubsection{Contribution and Outline}
The research of Gattuso et al.~\cite{gattuso2025} is extended here to fixed
points away from the origin, which are found numerically, classified by their
stability, and located over a range of the contralateral inhibition. At the
noise strength of their simulations, a unique stationary distribution, reached
from every initial state, is proved to exist, and the rate of convergence to it
and the dwell times near the attractors are measured. The question of the paper
is what becomes of the fixed points and of the noise-driven behavior when the
network is implemented in spiking neurons.
The spiking implementation analyzed here is a Spiking Neural Network (SNN) whose
neurons communicate by spikes and in which each unit of the network is
implemented with a population of Leaky Integrate-and-Fire (LIF) neurons.  LIF
neurons are chosen because most neuromorphic chips emulate LIF
dynamics~\cite[p.~2]{sandamirskaya2022}.  The SNN is realized under the Neural
Engineering Framework (NEF)~\cite{eliasmith2003} and built with
Nengo~\cite{bekolay2014}. Throughout the paper the SNN is called the NEF
realization of the reference model. An NEF realization has two inherent
departures from the function it implements: the spike noise, the fluctuation in
time of the decoded value about the value of the firing rates, and the static
distortion, a deterministic error of the decoded function that depends on the
represented value and is fixed when the decoders are computed.

The reference model and its NEF realization are two stochastic dynamical systems
of one family, driven by the same process noise sequence. When the same analysis
is applied to both systems, the NEF realization is found to depart from the
reference model in its fixed points, in the time spent at each, and in its rate
of convergence.

The two systems and the one-parameter family to which they belong are defined in
Section~\ref{sec:models}. The fixed points of the noise-free reference model are
given in Section~\ref{sec:fixed}. The theorem of uniform ergodicity of the
noise-driven reference model is stated and proved in Section~\ref{sec:ergodic},
and the measured rate of its convergence and the dwell times near its attractors
are reported in the same section. The results for the NEF realization are
presented in Section~\ref{sec:realization}. In Section~\ref{sec:discussion} the
results are cast in the safety framework of Dalrymple et
al.~\cite{dalrymple2024} and, for whole-brain emulation, in the terms of
Sandberg~\cite{sandberg2013}. The measurements that remain and the conclusion
are given in Section~\ref{sec:conclusion}.  The terms of dynamical systems and
Markov chains used in this paper are defined in plain language in the Glossary
of the Appendix.
Supplemental information, including code and data, will be made available at
\href{https://www.mind-guild.com}{\nolinkurl{www.mind-guild.com}}.
 \section{Models}
\label{sec:models}

\begin{figure}[h]
\centering
\includegraphics[width=0.8\columnwidth]{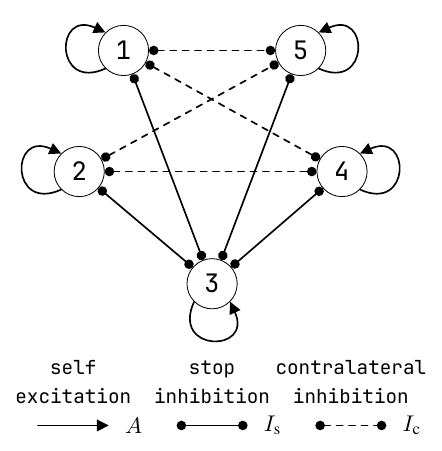}
\caption{The five-unit network, drawn after Fig.~3 A and F of Gattuso
et al.~\cite{gattuso2025}. Unit 3 is the stop unit, units 1 and 5 are the
pair weighted toward the ground speed, and units 2 and 4 the pair weighted
toward the angular rate.
The process noise and the odor inputs are not drawn.}
\label{fig:network}
\end{figure}

In the network analyzed by Gattuso et al.~\cite[Fig.~3A, p.~5]{gattuso2025},
shown in Fig.~\ref{fig:network}, units 1 and 2 are the movement-producing units
of the left side, units 4 and 5 their mirror images on the right side, and unit
3 is the stop unit. Units 1 and 5 are weighted toward the ground speed and units
2 and 4 toward the angular rate.  The units are connected by the self-excitation
$A$ of each unit, by the stop inhibition $\Is$ between the stop unit and each of
the other four units, and by the contralateral inhibition $\Ic$ between each
unit of the left pair and each unit of the right pair. Each of these connection
types has a single weight~\cite[Fig.~3A, p.~5]{gattuso2025}. The reference
model is a discrete-time nonlinear state-space
system, a difference equation for the state and an algebraic equation for the
output.  The NEF realization is a continuous-time nonlinear state-space system,
an ordinary differential equation for the state and algebraic equations for the
pre-activation and the output.  Every vector of this section is in $\Rset^5$ and
every matrix in $\Rset^{5 \times 5}$.

\subsection{Reference Model}

Let the pre-activation vector $\xv_k$ be the state at step $k$,
\mbox{$k = 0, 1, \ldots$}, the activity vector $\yv_k$ the output,
$\uv_k$ the exogenous input, and $\wv_k$ the process noise. The state
equation and the output equation are
\begin{equation}
  \xv_{k+1} = \Wm\, \av(\xv_k) + \uv_k + \wv_k, \qquad \yv_k = \av(\xv_k),
  \label{eq:ref_model}
\end{equation}
where $\Wm$ is the matrix of synaptic weights and the components of
$\av(\xv_k)$ are $a(x_i)$, $i \in \{1, 2, \ldots, 5\}$, with the strictly
increasing activation function
\begin{equation}
  a(x) = \frac{20}{1 + e^{-x/4}} - 10, \; \lim_{x \to \pm \infty} a(x) = \pm 10.
  \label{eq:act}
\end{equation}
The initial state is $\xv_0 = \xv_k\rvert_{k=0}$.
The process noise is $\wv_k \sim \Nn(\mathbf{0}, \Idm)$, independent
across steps and across units. It models the input that the DNs of each
unit receive from the neurons of the brain that project to them. The
independence of the process noise across units is a simplifying assumption
of Gattuso et al., made on the connectomic finding of Yang et
al.~\cite{yang2024} that turn-promoting DNs receive input from largely
nonoverlapping upstream neurons. Gattuso et al. write the model with the activity vector as the state. Under
the substitution $\yv_k = \av(\xv_k)$, \eqref{eq:ref_model} becomes their
state equation, $\yv_{k+1} = \av(\Wm\,\yv_k + \uv_k + \wv_k)$, and the two
equations have the same output sequence when $\yv_0 = \av(\xv_0)$. The pre-activation is adopted as
the state in \eqref{eq:ref_model} because the process noise is then
additive, so that the transition kernel of the model is the Gaussian
$\Nn(\Wm\,\av(\xv_k) + \uv_k, \Idm)$ from which the results of
Section~\ref{sec:ergodic} are derived. The matrix of synaptic weights is
\begin{align}
  \Wm &=
  \begin{pmatrix}
    A   & \Ii & \Is & \Ic & \Ic \\
    \Ii & A   & \Is & \Ic & \Ic \\
    \Is & \Is & A   & \Is & \Is \\
    \Ic & \Ic & \Is & A   & \Ii \\
    \Ic & \Ic & \Is & \Ii & A
  \end{pmatrix}
  \nonumber \\
  &=
  \begin{pmatrix}
    0.8   & 0     & -0.03 & \Ic   & \Ic   \\
    0     & 0.8   & -0.03 & \Ic   & \Ic   \\
    -0.03 & -0.03 & 0.8   & -0.03 & -0.03 \\
    \Ic   & \Ic   & -0.03 & 0.8   & 0     \\
    \Ic   & \Ic   & -0.03 & 0     & 0.8
  \end{pmatrix},
  \label{eq:W}
\end{align}
where $A$ is the self-excitation, $\Is$ the stop inhibition, $\Ii$ the
ipsilateral term, and $\Ic$ the contralateral inhibition.
The time step of the reference model is $h = \SI{20}{\milli\second}$, equal to
the sampling period of the fruit fly behavioral data~\cite[p.~10]{gattuso2025}.
The fixed points of the noise-free reference model and their stability depend
on the activation function $a$ and on the weight matrix $\Wm$. In the
linearization at the origin, each unit feeds its own pre-activation back to
itself through the slope $a'(0)$ of $a$ and the self-excitation $A$ of $\Wm$.
Consequently, the product $a'(0)\,A$ is the loop gain of the unit. Gattuso et
al.~\cite[p.~6]{gattuso2025} set the self-excitation at the stability
transition of the antisymmetric subsystem, $a'(0)\,A = 1$. In their
decomposition of the dynamics of the units, the antisymmetric subsystem controls
the angular velocity and a symmetric subsystem the forward velocity.
Since $a$
is bounded, $\norm{\Wm\,\av(\xv)}_2 \le 10\sqrt{5}\,\norm{\Wm}_2$ for every
$\xv$, so the state of the noise-free reference model is bounded after one step and the
growth away from the unstable origin, $\xv = \mathbf{0}$, is finite. At the
attractors, defined in Section~\ref{sec:fixed}, the slope of $a$
is sufficiently below $a'(0)$ for the eigenvalues of the Jacobian
$\Wm\,\operatorname{diag}\bigl(a'(x_1^\ast), \ldots, a'(x_5^\ast)\bigr)$ to lie inside the unit circle. Gattuso et al.~\cite[p.~10, and Fig.~3D,
p.~5]{gattuso2025} use $\Ic = -0.015$ for baseline walking, $\Ic = -0.025$ for the local
search that follows the loss of an attractive odor, named here the baseline
and the offset-search value, and $\Ic = 0$. The odor is represented in
$\uv_k$ by a steering input and a stop suppression~\cite[p.~10]{gattuso2025}.
The results of Section~\ref{sec:ergodic} hold for every constant input. The
census of the fixed points in Sections~\ref{sec:fixed}
and~\ref{sec:realization} and the measurements of Sections~\ref{sec:ergodic}
and~\ref{sec:realization} are made under the no-odor condition, $\uv_k =
\mathbf{0}$.
The ground speed and the angular rate of the fly are computed from the output
$\yv_k$ by the locomotor map of Gattuso et al.~\cite[p.~10]{gattuso2025}. Both
are zero when $y_3 \ge 0$. When $y_3 < 0$, the ground speed is a weighted sum
of $\max(0, y_1 + y_5)$ and $\max(0, y_2 + y_4)$, and the angular rate is a
weighted sum of $y_1 - y_5$ and $y_2 - y_4$.

\subsection{NEF Realization}

\subsubsection{Ensembles and Decoded Dynamics}

Under the NEF an ensemble represents a scalar by a nonlinear encoding in the
spike trains of its neurons, and a linear decoding of the low-pass filtered
spike trains returns an estimate of a chosen function of the
scalar~\cite{eliasmith2003}. Each unit $i \in \{1, 2, \ldots, 5\}$ of the
network is an ensemble of LIF neurons that represents the pre-activation $x_i$
of the unit, and the activation function $a$ of~\eqref{eq:act} is decoded from
the ensemble on every outgoing connection. The representational radius $R$ of
the ensemble is the half-width of the interval $|x| \le R$ of the scalar that
the ensemble represents. The scalar is divided by $R$ before it is encoded. The
encoder of a neuron is either $+1$
or $-1$. The tuning curve of the neuron is its firing rate as a function of the
represented scalar $x$. The tuning curve is zero on one side of its
threshold, a value of $x$. On the other side it increases with the product
of the encoder and $x$ and equals the maximum firing rate of the neuron
where the product is $R$. The decoded function of an ensemble, $\ahat_i$, is
the map from the represented scalar $x$ to the decoded value, a weighted sum of
the tuning curves of its neurons. Its weights are the decoders, computed by a
regularized least-squares fit of the sum to $a$ on $|x| \le R$.

Over the connections between the ensembles, one from ensemble $j$ to ensemble
$i$ for each nonzero element $W_{ij}$, the decoded activities, weighted by
$\Wm$, are fed back to
the ensembles through the synapse, a first-order low-pass filter of time
constant $\tau$. Let $\rv(t)$, $t \ge 0$, be the output of this filter, $\wv(t)$
the process noise of the NEF realization, and $\xv(t) = \rv(t) + \wv(t)$ the
pre-activation that the ensembles represent.  The reference model and its NEF
realization are driven by the same process noise sequence, $\wv_k$. The process
noise $\wv(t)$ in the NEF realization is the zero-order hold of $\wv_k$, $\wv(t)
= \wv_k$ for $kh \le t < (k+1)h$, and is called the held-sample noise.  Let the
spike noise $\boldsymbol{\xi}(t)$ be the difference between the signals decoded
from the spike trains and the values of the decoded functions of the ensembles
at $\xv(t)$. The decoded dynamics are modeled as the first-order lag of the
synapse, \begin{equation} \tau\,\dot{\rv} = -\rv + \Wm\,\yv + \uv(t), \quad \xv
= \rv + \wv, \quad \yv = \ahatv(\xv) + \boldsymbol{\xi}(t), \label{eq:nengo}
\end{equation} where the components of $\ahatv(\xv)$ are the decoded functions
of the ensembles, $\ahat_i(x_i)$, $i \in \{1, 2, \ldots, 5\}$, \begin{equation}
\ahatv(\xv) = \av(\xv) + \mathbf{e}(\xv), \label{eq:ahat} \end{equation} and
$\mathbf{e}(\xv) = [e_1(x_1), \ldots, e_5(x_5)]^{\mathrm{T}}$ is the static
distortion. The function $e_i$ is the error of the fit of the decoders of
ensemble $i$, the equivalent of a scale-factor and nonlinearity error. Its
values are fixed when the decoders are computed, before the first step of the
Nengo simulation. The initial condition of~\eqref{eq:nengo} is $\rv_0 = \rv(0)$.
The static distortion and the spike noise are the two inherent departures of the
NEF realization from the activation function $a$ that it implements.

\subsubsection{Parameters}
Each ensemble has 200 LIF neurons and a representational radius of 12, and
is built in Nengo 4.1~\cite{bekolay2014} with its default distributions.
The values of the encoders are either $+1$ or $-1$ in equal parts. The
products of the encoders and the thresholds of the tuning curves are uniform
on $[-R, 0.9R)$.
The maximum firing rates are uniform between \SI{200}{\per\second} and
\SI{400}{\per\second}. The membrane time constant $\tau_{\mathrm{RC}}$ of the
LIF neurons equals the synapse time constant,
$\tau_{\mathrm{RC}} = \tau = \SI{20}{\milli\second}$, and their refractory
period is $\tau_{\mathrm{ref}} = \SI{2}{\milli\second}$. In Nengo the state
of~\eqref{eq:nengo} is propagated in time steps of \SI{1}{\milli\second}.

\subsubsection{Parameter Rationale}
The four ensembles of the movement-producing units comprise 800 neurons, 200 in
each, a cardinality similar to that of the DNs that target the legs in the male
nerve cord connectome, up to about 900 in all. About 400 of these DNs target
the legs alone, and up to about 500 more target the legs together with other
regions~\cite[p.~58]{cheong2024}. The leg DNs are identifiable bilateral
pairs~\cite{namiki2018}, whereas the tuning curves of the neurons of an ensemble
are random draws from the distributions stated above, with no neuron standing
for a particular DN. The agreement with the connectome is therefore in the count
alone. The stop ensemble has 200 neurons by choice.

Eliasmith and Anderson~\cite[Sec.~2.3.3, p.~47, and Sec.~5.3.1, pp.~136
and~138]{eliasmith2003} show that the mean square error due to noise of an NEF
representation falls as the inverse of the number of neurons.
The result holds for spiking neurons with filtered spike trains, the case of
the NEF realization, and for rate neurons with added noise. Consequently, the
standard deviation of the spike noise of an ensemble, the square root of this
error, falls as the inverse square root of its number of neurons.

The radius 12 is 1.5 times the envelope $|x| \le 8$ of the components of the
pre-activation under the process noise. Without noise, $|x_i| \le 10 \sum_j
|W_{ij}| \le 9.2$ after one step for every unit. In each of the 60 runs of the
reference model described in Section~\ref{subsec:dwell}, the state is
propagated for \SI{2000}{\second}, i.e., \num{100000} steps of $h$, so that the
60 runs together hold \num{6e6} states. Fewer than \SI{0.04}{\percent} of their
components lie outside the envelope.

The maximum firing rates are kept at Nengo's default because the average
firing rates at the attractors lie within the dynamic range of the two
steering DNs that Yang et al.~\cite{yang2024} record in walking flies. The
NEF realization is built from 20 network seeds, and the network built from
one seed is called an instance throughout the paper. At
the attractors of the reference model, whose components
$x_i^\ast$, $i \in \{1, 2, \ldots, 5\}$, satisfy $|x_i^\ast| \le 4.7$, in
each of the 20 instances,
the average firing rate of the 200 neurons of a unit is between
\SI{70}{\per\second} and \SI{111}{\per\second}. About half of the neurons are
active, with an average firing rate between \SI{148}{\per\second} and
\SI{204}{\per\second}. In DNa02 they report a stride-locked modulation of the
firing rate of about \SI{15}{\per\second}, approximately \SI{10}{\percent} of
the dynamic range of the cell~\cite[p.~6299]{yang2024}. In DNg13 depolarizing
current raises the firing rate above \SI{100}{\per\second}, and above
\SI{130}{\per\second} in the trials they analyze~\cite[pp.~e8
and~e12]{yang2024}. In paired recordings of DNa02 in walking flies,
Rayshubskiy et al. bin the firing rates of the right and the left cell
between 0 and \SI{100}{\per\second}, and the rates of an example recording
rise above \SI{100}{\per\second}~\cite[Fig.~3B and~3D, p.~6]{rayshubskiy2024}.
The mean firing rate of DNa02 over seven flies stays below
\SI{45}{\per\second} across the transitions between walking and
immobility~\cite[Fig.~6B, p.~12]{rayshubskiy2024}. The comparison is
therefore one of range, not of operating rate: the average firing rates of
the NEF realization lie within the range of these cells and above the mean
rate of DNa02 during walking.

\subsection{Reference Model and Its NEF Realization as One Family}

\begin{proposition}[Reference Model as a Discretization of the Langevin Equation]
\label{prop:euler}
Let $\uv$ be constant, $\mathbf{B}$ a standard Brownian motion on
$\Rset^5$~\cite{oeksendal1998} and $\sqrt{q}$ the intensity of the noise in the
Langevin equation
\begin{equation}
  \tau\,d\xv = \bigl[-\xv + \Wm\,\av(\xv) + \uv\bigr]\,dt + \sqrt{q}\;d\mathbf{B},
  \label{eq:langevin}
\end{equation}
with the initial state $\xv(0) = \xv_0$. The Euler-Maruyama discretization
of~\eqref{eq:langevin} with the time step $h = \tau$ and the initial state
$\xv_0$ is the state equation~\eqref{eq:ref_model} if and only if
$q = \tau$.
\end{proposition}
\begin{proof}
The Euler-Maruyama discretization~\cite[Sec.~4, Eq.~(4.3), p.~532]{higham2001}
of~\eqref{eq:langevin} with the time step $h$ and the initial state $\xv_0$ is
\begin{equation*}
  \begin{aligned}
    \xv_{k+1} = \xv_k &+ \frac{h}{\tau}\bigl[-\xv_k + \Wm\,\av(\xv_k) + \uv\bigr] \\
                      &+ \frac{\sqrt{q}}{\tau}\bigl[\mathbf{B}_{(k+1)h} - \mathbf{B}_{kh}\bigr],
  \end{aligned}
\end{equation*}
\mbox{$k = 0, 1, \ldots$}, with independent increments
$\mathbf{B}_{(k+1)h} - \mathbf{B}_{kh} \sim \Nn(\mathbf{0}, h\,\Idm)$. At
$h = \tau$ the terms $\xv_k$ and $-(h/\tau)\,\xv_k$ cancel, and the covariance
of the noise term is $(q/\tau)\,\Idm$. Consequently, the noise term has the
unit covariance of $\wv_k$ if and only if $q = \tau$.
\end{proof}

The noise intensity of~\eqref{eq:langevin} that corresponds to the reference
model is therefore $q = \tau$.  With $\wv_k = \mathbf{0}$ the fixed points
of~\eqref{eq:ref_model} are solutions of $-\xv + \Wm\,\av(\xv) + \uv =
\mathbf{0}$. The left side of this equation is the coefficient of $dt$
in~\eqref{eq:langevin}, the drift of the Langevin equation in its lag form.
With the noise removed, $q = 0$, \eqref{eq:langevin} is the ordinary
differential equation $\tau\,\dot{\xv} = -\xv + \Wm\,\av(\xv) + \uv$, whose
fixed points are the zeros of the drift. The fixed points of
Section~\ref{sec:fixed} are therefore also the fixed points of this equation.
The two systems are members of one family of discretizations of the
first-order lag in~\eqref{eq:langevin}, whose input is $\Wm\,\yv + \uv$.
The members differ in the decay of the free response of the first-order lag
over the interval $h$ between two samples of the process noise. In the
Euler-Maruyama step of the reference
model at $h = \tau$ the free response decays to zero, and in the continuous-time
lag~\eqref{eq:nengo} of the NEF realization it decays to $e^{-1}$ of its
initial value. The NEF realization therefore departs from the reference model
in three respects: the discretization of the first-order lag, the static
distortion, and the spike noise.  The question of the paper, what becomes of
the fixed points and of the noise-driven behavior when the network is
implemented in spiking neurons, is answered by measuring how much the NEF
realization differs from the reference model in the location of its fixed
points, in the time spent at each, and in its rate of convergence.
 \section{Fixed Points of the Noise-Free Reference Model}
\label{sec:fixed}

With the process noise removed and under the no-odor condition, the
reference model~\eqref{eq:ref_model} reduces to $\xv_{k+1} = \Wm\,\av(\xv_k)$,
called the noise-free reference model throughout the paper. The fixed points
of the noise-free reference model are the solutions of
$\xv^\ast = \Wm\,\av(\xv^\ast)$. The Jacobian of the noise-free
reference model at the state $\xv$ is
\begin{equation}
  \begin{aligned}
    \Jm(\xv) &= \Wm\,\Dm(\xv), \\
    \Dm(\xv) &= \operatorname{diag}\bigl(a'(x_1), \ldots, a'(x_5)\bigr),
  \end{aligned}
  \label{eq:jac}
\end{equation}
where $\Dm(\xv) \succ 0$ because $a' > 0$ on $\Rset$. The noise-free reference
model is a discrete-time system, so a fixed point $\xv^\ast$ is stable if
$\abs{\lambda_i\bigl(\Jm(\xv^\ast)\bigr)} < 1$,
$i \in \{1, 2, \ldots, 5\}$~\cite[Theorem~1.2, p.~17]{kuznetsov1998}, and
a stable fixed point is called an attractor throughout the paper.
By Proposition~\ref{prop:real}, the eigenvalues of $\Jm(\xv)$ are real at every
state $\xv \in \Rset^5$, and they are positive if $\Wm \succ 0$. The condition
$\Wm \succ 0$ holds over the range of $\Ic$ swept in this section,
by~\eqref{eq:specW}, so the stability test reduces to the verification of the
inequality $\lambda_{\max}\bigl(\Jm(\xv^\ast)\bigr) < 1$.

\begin{proposition}[Spectrum of the Jacobian]
\label{prop:real}
Let $\lambda_i\bigl(\Jm(\xv)\bigr)$, $i \in \{1, 2, \ldots, 5\}$, be the
eigenvalues of $\Jm(\xv)$. For every $\xv \in \Rset^5$,
$\lambda_i\bigl(\Jm(\xv)\bigr) \in \Rset$, $i \in \{1, 2, \ldots, 5\}$, and
if $\Wm \succ 0$, then $\lambda_i\bigl(\Jm(\xv)\bigr) > 0$,
$i \in \{1, 2, \ldots, 5\}$.
\end{proposition}
\begin{proof}
Since $a'(x_i) > 0$ for every $i$, $\Dm \succ 0$ and
$\Dm^{1/2} = \operatorname{diag}\bigl(\sqrt{a'(x_1)}, \ldots, \sqrt{a'(x_5)}\bigr)$
is invertible. Then
\begin{equation*}
  \begin{aligned}
    \Dm^{1/2}\,\Jm\,\Dm^{-1/2} &= \Dm^{1/2}\,\Wm\,\Dm^{1/2} =: S, \\
    S^{\mathrm{T}} &= \Dm^{1/2}\,\Wm^{\mathrm{T}}\,\Dm^{1/2} = S,
  \end{aligned}
\end{equation*}
since $\Wm^{\mathrm{T}} = \Wm$. Hence $\Jm$ is similar to the symmetric
matrix $S$ and $\lambda_i(\Jm) = \lambda_i(S) \in \Rset$~\cite[Sec.~7.1.1,
p.~349, and Theorem~8.1.1, p.~440]{golub2013}. If $\Wm \succ 0$,
then for every $\mathbf{v} \ne \mathbf{0}$
\begin{equation*}
  \mathbf{v}^{\mathrm{T}} S\,\mathbf{v}
  = \bigl(\Dm^{1/2}\mathbf{v}\bigr)^{\mathrm{T}} \Wm \bigl(\Dm^{1/2}\mathbf{v}\bigr) > 0,
\end{equation*}
so $S \succ 0$ and $\lambda_i(\Jm) = \lambda_i(S) > 0$.
\end{proof}

The eigenvalues of $\Wm$ in~\eqref{eq:W}, with $\Ii = 0$, are
\begin{equation}
  A, \quad A, \quad A - 2\Ic, \quad A + \Ic \pm \sqrt{\Ic^2 + 4\Is^2}.
  \label{eq:specW}
\end{equation}
Over the range $\Ic \in [-0.040, 0]$ swept in this section the five
eigenvalues are positive, so $\Wm \succ 0$.

The fixed points of the noise-free reference model are found by a numerical
census at each of the three values of $\Ic$. The equation
$\xv = \Wm\,\av(\xv)$ is solved from \num{6000} starts, each
with the components of $\xv$ drawn independently from a uniform distribution on
$[-14, 14]$. A state $\xv$ is considered a root if its residual
$\norm{\xv - \Wm\,\av(\xv)}_2$ is below $10^{-10}$. Roots equal after rounding
to two decimal places are counted as one fixed point. The census finds 3, 5,
and 9
fixed points at $\Ic = 0$, $-0.015$, and $-0.025$, respectively. A second census
from \num{60000} starts finds the same set of fixed points, so the census is
complete to the extent of the search.

\paragraph*{Census Settings}
Since $\abs{a(x)} < 10$ for every $x \in \Rset$, every fixed point satisfies
$\abs{x_i^\ast} \le 10 \sum_j \abs{W_{ij}} \le 9.2$,
$i \in \{1, 2, \ldots, 5\}$, so the cube $[-14, 14]^5$ of the starts contains
every fixed point. The starts are drawn from a uniform distribution, which
places the same density of starts everywhere in the cube. At a fixed point
other than the origin, the smallest singular value of
$\Idm - \Jm(\xv^\ast)$ is at least $0.015$, so a state whose residual is
below $10^{-10}$ lies, to first order, within $7 \times 10^{-9}$ of the fixed
point. The census finds the same fixed points with a tolerance of $10^{-12}$.
With $10^{-8}$ the origin is counted three times at $\Ic = 0$, and with
$10^{-14}$ two fixed points are not found at $\Ic = -0.015$. At the origin
$\Jm$ has eigenvalues equal to one. Along their eigenvectors the residual is
of third order in the distance from the origin, and the accepted states lie
up to $4.2 \times 10^{-3}$ from it. Rounding to two decimal places counts
these states as one fixed point, whereas rounding to three decimal places
counts the origin more than once. Any two fixed points are at least $2.16$
apart. With \num{6000} starts, the fixed point found least often, the origin,
is found 36, 18, and 10 times at $\Ic = 0$, $-0.015$, and $-0.025$,
respectively.

Table~\ref{tab:fixed} lists one fixed
point for each behavior. The left-right mirror exchanges unit 1 with unit 5
and unit 2 with unit 4, and the mirror image of a tabulated fixed point has
the same behavior and stability and is omitted from the table. Since the
activation function $a$ is odd, the sign flip $-\xv^\ast$ of a fixed point is
also a fixed point, and it
is tabulated if its behavior differs. A fixed point with
$\rho = \lambda_{\max}\bigl(\Jm(\xv^\ast)\bigr) < 1$ is an attractor, and the
others are saddles, with $\lambda_{\min}\bigl(\Jm(\xv^\ast)\bigr) < 1 < \rho$.
Every tabulated fixed point other than
the origin is hyperbolic, with
$\abs{\lambda_i\bigl(\Jm(\xv^\ast)\bigr) - 1} \ge 0.015$,
$i \in \{1, 2, \ldots, 5\}$. At the origin
$\Jm$ has two eigenvalues equal to one at every $\Ic$, along the differences
of the two units of one side, and a third at $\Ic = 0$.

\begin{table}[t]
\caption{Fixed Points of the Noise-Free Reference Model at the Three
Published Values of $\Ic$}
\label{tab:fixed}
\centering
\setlength{\tabcolsep}{3pt}
\renewcommand{\arraystretch}{1.2}
\begin{tabular}{|S[table-format=-1.3, mode=math]|l|c|l|}
\hline
{$\Ic$} & $\yv^\ast = \av(\xv^\ast)$ & $\rho$ & \textbf{Behavior} \\
\hline
0        & $(3.77, 3.77, -5.20, 3.77, 3.77)$    & $0.881$ & walk \\
         & $(-3.77, -3.77, 5.20, -3.77, -3.77)$ & $0.881$ & stop \\
         & $\mathbf{0}$                          & $1.075$ & rest \\
\hline
-0.015   & $(2.77, 2.77, -4.75, 2.77, 2.77)$    & $0.958$ & walk \\
         & $(-2.77, -2.77, 4.75, -2.77, -2.77)$ & $0.958$ & stop \\
         & $(-3.25, -3.25, 0, 3.25, 3.25)$      & $1.030$ & turn \\
         & $\mathbf{0}$                          & $1.059$ & rest \\
\hline
-0.025   & $(4.41, 4.41, -2.50, -3.68, -3.68)$  & $0.964$ & walk-and-turn \\
         & $(3.68, 3.68, 2.50, -4.41, -4.41)$   & $0.964$ & stop-with-bias \\
         & $(2.11, 2.11, -4.38, 2.11, 2.11)$    & $1.015$ & walk \\
         & $(-2.11, -2.11, 4.38, -2.11, -2.11)$ & $1.015$ & stop \\
         & $(-4.10, -4.10, 0, 4.10, 4.10)$      & $1.020$ & turn \\
         & $\mathbf{0}$                          & $1.062$ & rest \\
\hline
\multicolumn{4}{|p{0.92\columnwidth}|}{\raggedright The network is symmetric between its left and right
sides. A fixed point with unequal sides has a mirror image with the sides
exchanged, and the image is omitted from the table.} \\
\hline
\end{tabular}
\end{table}

\begin{figure*}[t]
\centering
\includegraphics[trim=4pt 4pt 4pt 4pt]{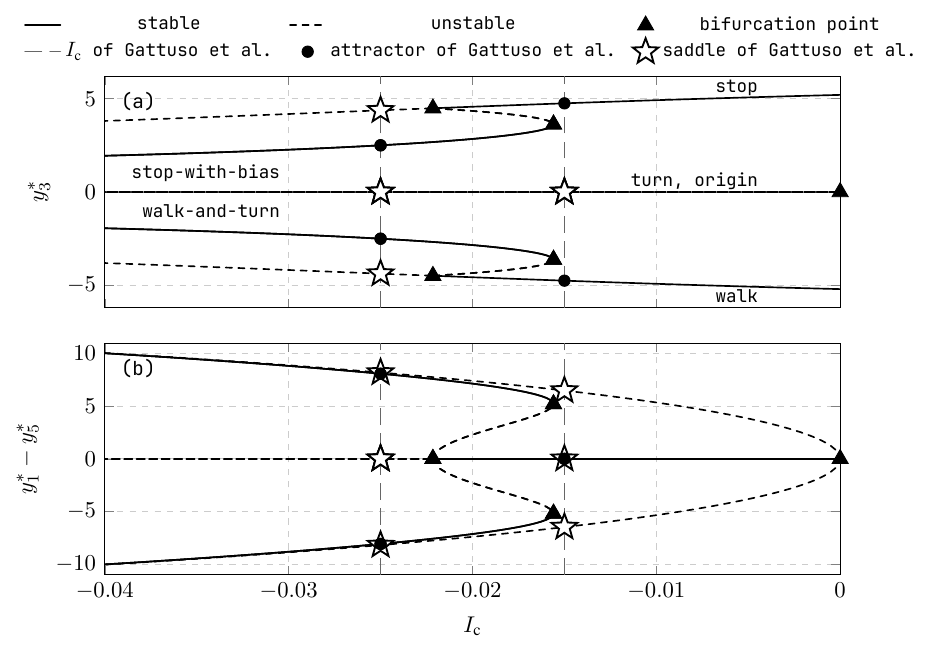}
\caption{Bifurcation diagram of the noise-free reference model over the
contralateral inhibition $\Ic$: (a) the stop unit's activity $y_3^\ast$ and
(b) the left-right asymmetry $y_1^\ast - y_5^\ast$ of every fixed point.
The bifurcation points are the pitchfork at the origin at $\Ic = 0$, the
saddle-node at $\Ic = -0.0156$, and the pitchfork on the walk and stop
states at $\Ic = -0.0222$. The asymmetry of the angular rate pair,
$y_2^\ast - y_4^\ast$, equals $y_1^\ast - y_5^\ast$ at every point of the
sweep and is not shown.}
\label{fig:bifurcation}
\end{figure*}

Fig.~\ref{fig:bifurcation} shows the fixed points of the noise-free
reference model over $\Ic$ in steps of
$-0.00025$. In the direction of deepening inhibition, the sweep has
three regimes, defined as consecutive intervals of $\Ic$, each with a
distinct set of attractors. The regimes are separated by the saddle-node
bifurcation at $\Ic = -0.0156$ and by the pitchfork bifurcation on the walk
and stop states at $\Ic = -0.0222$. In the first regime,
$\Ic \in (-0.0156, 0]$, the attractors are the walk and stop states. In the
second regime, $\Ic \in (-0.0222, -0.0156)$, the reference model has six
attractors, the walk and stop states and four asymmetric states, namely two
walk-and-turn and two stop-with-bias states. In the third regime,
$\Ic \in [-0.040, -0.0222)$, the four asymmetric states are the only
attractors.

Let $\mathbf{b} = (1, 1, 0, -1, -1)^{\mathrm{T}}$ be the eigenvector of
$\Wm$ for the eigenvalue $A - 2\Ic$ in~\eqref{eq:specW}. In a state
$\xv = z\,\mathbf{b}$, $z \in \Rset$, the parameter $z$ is the
pre-activation of the two units of one side and $-z$ that of the two units
of the other side, while the stop unit is at zero. The eigenvalue of
$\Jm(\mathbf{0})$ along $\mathbf{b}$ is $(A - 2\Ic)\,a'(0) = 1 - 2.5\,\Ic$,
the eigenvalue of the antisymmetric subsystem, equal to one at $\Ic = 0$
since $a'(0)\,A = 1$ (Section~\ref{sec:models}). The origin is
therefore unstable along $\mathbf{b}$ for every $\Ic < 0$. The two turn
states are the other fixed points on the line along $\mathbf{b}$, and they
are saddles. Since the activation function $a$ is odd,
$\Wm\,\av(z\,\mathbf{b}) = (A - 2\Ic)\,a(z)\,\mathbf{b}$ for every
$z \in \Rset$, so $z\,\mathbf{b}$ is a fixed point if and only if
$z = (A - 2\Ic)\,a(z)$. Since $a'' = -a\,a'/40$, $a$ is concave on
$(0, \infty)$, and $a(z)/z$ decreases strictly on that interval, with
$\lim_{z \to 0^+} a(z)/z = a'(0)$ and $\lim_{z \to \infty} a(z)/z = 0$. A
solution $z^\ast > 0$ of $z = (A - 2\Ic)\,a(z)$ therefore exists if and only
if $(A - 2\Ic)\,a'(0) > 1$, i.e., $\Ic < 0$. The turn states are
$\pm z^\ast\,\mathbf{b}$, and at
$\Ic = 0$ they coincide with the origin.

Each of the four asymmetric attractors is paired with a saddle, and at the
pitchfork bifurcation at $\Ic = -0.0222$ the four saddles coincide with the
walk and stop states, which are saddles for every $\Ic < -0.0222$. The
origin is a saddle at every $\Ic$. At a walk-and-turn state the activity of
the stop unit is below zero and the left pair and the right pair are
unequal, so the fly walks while turning to one side. At a stop-with-bias
state the activity of the stop unit is above zero. Positive activity of the
stop unit suppresses forward movement and turning~\cite[Fig.~3B, p.~5]{gattuso2025}.
The same asymmetry is therefore latent until the activity of the stop unit
falls below zero.

The baseline value $\Ic = -0.015$ lies in the first regime and the
offset-search value $\Ic = -0.025$ in the third, \SI{13}{\percent} beyond
the value of $\Ic$ at which the pitchfork bifurcation occurs. Gattuso et al.~\cite{gattuso2025} account
for the change of behavior between the two values by the linearization of
the network at the origin, where the antisymmetric
subsystem is unstable at both. The census of Table~\ref{tab:fixed} adds the
fixed points away from the origin, which the linearization does not
describe. The origin is a saddle at both values, the attractors lie away
from it, and the change of behavior is a change of these attractors through
two bifurcations, the saddle-node at $\Ic = -0.0156$ and the pitchfork at
$\Ic = -0.0222$. At the offset-search
value, the prolonged turning that Gattuso et al.~\cite[p.~6]{gattuso2025}
attribute to the instability of the antisymmetric subsystem is, in the
nonlinear model, time spent near the walk-and-turn attractors.
 \section{Ergodicity and Convergence}
\label{sec:ergodic}

Theorem~\ref{thm:ergodic} states that the noise-driven reference model under a
constant input has a unique stationary distribution, to which the law of the
state converges from every initial state. The proof is by minorization: the
density of the transition kernel is bounded below, uniformly over the
state, by one function of positive mass, and the bound $R_{\mathrm{b}}$
on the mean of the kernel makes the lower bound uniform.
The total variation bound~\eqref{eq:tvbound} of the theorem is overly
conservative for an estimate of the number of steps to stationarity, so the
rate of convergence is measured by a synchronous coupling of two copies of the
chain. The dwell
times near the attractors and the density of the state complete the
description of where the state spends its time.

\subsection{Stationary Distribution}

The input of the noise-driven reference model~\eqref{eq:ref_model} is
assumed constant, $\uv_k = \uv, \; k = 0, 1, \ldots$. In the experiment of
Gattuso et al.~\cite[Fig.~1]{gattuso2025} the odor is presented for
\SI{10}{\second} during a trial of total duration \SI{70}{\second} in a laminar
wind tunnel, so the stop suppression that represents the odor
in~\eqref{eq:ref_model} is constant before, during, and after the
presentation.
The steering input of Gattuso et al.~\cite[p.~10]{gattuso2025}
depends on the heading of the fly, which is computed by the locomotor map from
the outputs of the network. That feedback is outside the scope of this study,
so the steering input is set to zero, and the results of this section hold on
each of the three intervals. Under a constant input, the reference model is a time-homogeneous
Markov chain on $\Rset^5$~\cite[Sec.~3.4.1]{meyn1993} with the transition
kernel
\begin{equation}
  P(\xv, \cdot) = \Nn\bigl(\mathbf{m}(\xv), \Idm\bigr), \qquad
  \mathbf{m}(\xv) = \Wm\,\av(\xv) + \uv,
  \label{eq:kernel}
\end{equation}
where the mean $\mathbf{m}(\xv)$ ranges over a bounded set. The activation function
satisfies $\abs{a(x_i)} < 10$ for each of the five units, so
$\norm{\av(\xv)}_2 < 10\sqrt{5}$ and
$\norm{\mathbf{m}(\xv) - \uv}_2 = \norm{\Wm\,\av(\xv)}_2 \le
10\sqrt{5}\,\norm{\Wm}_2 =: R_{\mathrm{b}}$ for every $\xv \in \Rset^5$.
The bound $R_{\mathrm{b}}$ depends on the model only through $\norm{\Wm}_2$.
Let $\mathcal{B}(\Rset^5)$ be the Borel $\sigma$-algebra of $\Rset^5$,
and let $E \in \mathcal{B}(\Rset^5)$ be a Borel set. For two probability
measures $\nu_1$ and $\nu_2$ on $\mathcal{B}(\Rset^5)$, let
$\norm{\nu_1 - \nu_2}_{\mathrm{TV}} = \sup_{E \in \mathcal{B}(\Rset^5)}
\abs{\nu_1(E) - \nu_2(E)}$ be their total variation
distance~\cite[Sec.~3.1, p.~28]{roberts2004}, the largest difference between the
probabilities of one Borel set under $\nu_1$ and under $\nu_2$.

\begin{theorem}[Uniform Ergodicity]
\label{thm:ergodic}
Let $\uv$ be the constant input of~\eqref{eq:ref_model}, and let
$P^n(\xv_0, \cdot)$, $n \in \{1, 2, \ldots\}$, be the $n$-step transition law
of the chain~\eqref{eq:kernel}, the distribution of the state $\xv_n$
of~\eqref{eq:ref_model} started at $\xv_0$, after $n$ steps of length
$h$~\cite[p.~28]{roberts2004}. The chain has a unique stationary distribution
$\pi$, the probability measure on $\mathcal{B}(\Rset^5)$ with
$\int_{\Rset^5} \pi(d\xv)\,P(\xv, E) = \pi(E)$ for every
$E \in \mathcal{B}(\Rset^5)$~\cite[Eq.~(4), p.~21]{roberts2004}. There exists
$\epsilon \in (0, 1)$ such that for every initial state $\xv_0 \in \Rset^5$
and every $n \in \{1, 2, \ldots\}$,
\begin{equation}
  \norm{P^n(\xv_0, \cdot) - \pi}_{\mathrm{TV}} \le (1 - \epsilon)^n .
  \label{eq:tvbound}
\end{equation}
\end{theorem}
\begin{proof}

The four steps of the proof follow Roberts and Rosenthal~\cite{roberts2004}.

In step~1 the density of the kernel is bounded below, uniformly over the state,
by a function $g$ of positive mass $\epsilon$. In step~2 the bound is cast as
the minorization $P(\xv, E) \ge \epsilon\,\eta(E)$ of the kernel by the
probability measure $\eta = g / \epsilon$, for every state and every Borel set
$E$, so that the whole state space is a small set. In step~3 the kernel is
written as $\epsilon\,\eta + (1 - \epsilon)\,Q$ with $Q$ a Markov kernel, under
which the total variation distance between two laws is contracted by the factor
$1 - \epsilon$, and the existence and the uniqueness of $\pi$ follow from the
contraction. In step~4 two laws of the chain~\eqref{eq:kernel} are compared, the law
started at the state $\xv_0$, written as a probability measure, and the law
started in $\pi$. Because the input is constant, one kernel $P$ acts at
every step, so after $n$ steps the first law is $P^n(\xv_0, \cdot)$ and the
second is still $\pi$, by step~3. The contraction applied $n$ times to the
pair is the bound~\eqref{eq:tvbound}.
\begin{enumerate}
\item \emph{Lower bound on the kernel density.} Let $\phi$ be the density of
$\Nn(\mathbf{0}, \Idm)$, the distribution of the process noise $\wv_k$ of the
reference model~\eqref{eq:ref_model}. Since $\wv_k$ is Gaussian with unit
covariance on $\Rset^5$, $\phi$ has the closed form $\phi(\yv) = (2\pi)^{-5/2}
\exp\bigl(-\norm{\yv}_2^2/2\bigr)$, $\yv \in \Rset^5$.  By~\eqref{eq:kernel},
for every $\xv$ the density of $P(\xv, \cdot)$ is $\phi(\cdot -
\mathbf{m}(\xv))$ with $\norm{\mathbf{m}(\xv) - \uv}_2 \le R_{\mathrm{b}}$, so
it is bounded below, uniformly in $\xv$, by
\begin{equation*}
  \begin{aligned}
    g(\yv) &:= \inf_{\norm{\mathbf{m} - \uv}_2 \le R_{\mathrm{b}}}
              \phi(\yv - \mathbf{m}) \\
           &= (2\pi)^{-5/2}
              \exp\bigl[-\tfrac{1}{2}\bigl(\norm{\yv - \uv}_2
              + R_{\mathrm{b}}\bigr)^2\bigr], \quad \yv \in \Rset^5,
  \end{aligned}
\end{equation*}
since $\phi$ decreases strictly with $\norm{\cdot}_2$ and, by the triangle
inequality, the largest value of $\norm{\yv - \mathbf{m}}_2$ over the ball is
$\norm{\yv - \uv}_2 + R_{\mathrm{b}}$. Hence $0 < g(\yv) < \phi(\yv - \uv)$ for
every $\yv \in \Rset^5$, since $R_{\mathrm{b}} > 0$. Let
\begin{equation*}
  \epsilon := \int_{\Rset^5} g(\yv)\,d\yv
\end{equation*}
be the mass of $g$. Then $0 < \epsilon < \int_{\Rset^5} \phi(\yv - \uv)\,d\yv =
1$.
\item \emph{Minorization.} For every Borel set $E$,
\begin{equation*}
  P(\xv, E) = \int_E \phi(\yv - \mathbf{m}(\xv))\,d\yv
  \ge \int_E g(\yv)\,d\yv = \epsilon\,\eta(E).
\end{equation*}
In the definition of
Section~3.3 of~\cite{roberts2004}, a set $C \subseteq \Rset^5$ is small if there
exist $n_0 \in \{1, 2, \ldots\}$, $\epsilon > 0$, and a probability measure $\eta$
such that the $n_0$-step transition law satisfies $P^{n_0}(\xv, \cdot) \ge
\epsilon\,\eta(\cdot)$ for every $\xv \in C$. The whole state space $\Rset^5$ is
therefore small with $n_0 = 1$ and with $\epsilon \in (0, 1)$ as shown in
step~1.
\item \emph{Existence and uniqueness of $\pi$.}
Theorem~8 of~\cite{roberts2004} assumes a stationary distribution; the existence
of $\pi$ is proved here with the results of steps~1 and~2. The kernel is
written as $\epsilon\,\eta + (1 - \epsilon)\,Q$ with $Q$ a Markov kernel, the
total variation distance between two laws is contracted under $P$ by the
factor $1 - \epsilon$. The distribution $\pi$ is constructed as a series in
$\eta$ and the powers of $Q$ and shown to be invariant under $P$, and the
uniqueness of $\pi$ follows from the contraction. By steps~1 and~2, $Q(\xv, \cdot) :=
[P(\xv, \cdot) - \epsilon\,\eta(\cdot)]/(1 - \epsilon)$ is a Markov kernel. For
probability measures $\nu_1$ and $\nu_2$ on $\mathcal{B}(\Rset^5)$, with
$(\nu_1 P)(E) := \int \nu_1(d\xv)\,P(\xv, E)$ and
$(\nu_1 Q)(E) := \int \nu_1(d\xv)\,Q(\xv, E)$,
\begin{gather*}
  \nu_1 P - \nu_2 P = (1 - \epsilon)(\nu_1 Q - \nu_2 Q), \\
  \norm{\nu_1 P - \nu_2 P}_{\mathrm{TV}} \le (1 - \epsilon)
  \norm{\nu_1 - \nu_2}_{\mathrm{TV}},
\end{gather*}
where the inequality follows from Proposition~3(d) of~\cite[p.~28]{roberts2004},
$\norm{\nu_1 Q - \nu_2 Q}_{\mathrm{TV}} \le \norm{\nu_1 - \nu_2}_{\mathrm{TV}}$
for the Markov kernel $Q$.
The split $P = \epsilon\,\eta + (1 - \epsilon)\,Q$, in which the state at
each step is drawn from $\eta$ with probability $\epsilon$ and otherwise
from $Q$, is the splitting technique of
Nummelin~\cite[Sec.~2, p.~311]{nummelin1978} and the regeneration scheme of
Athreya and Ney~\cite[Sec.~3, Eq.~(3.3), p.~495]{athreya1978}, on which
Roberts and Rosenthal~\cite[Sec.~4.2, p.~43]{roberts2004} build their
coupling. Substitution of the split $P = \epsilon\,\eta + (1 - \epsilon)\,Q$ into the
stationarity equation $\pi P = \pi$ gives $\pi = \epsilon\,\eta + (1 - \epsilon)\,\pi Q$.
The distribution $\pi\eta = \pi(\Rset^5)\,\eta = \eta$ because $\eta$ does not
depend on the state and $\pi$ has unit mass. The solution of the equation by
recursive substitution is a series in $\eta$ and the powers of $Q$. Let
\begin{equation*}
  \pi := \epsilon \sum_{k=0}^{\infty} (1 - \epsilon)^k\,\eta Q^k,
\end{equation*}
where $\eta Q^0 := \eta$ and $\eta Q^k := (\eta Q^{k-1})\,Q$ for
$k \in \{1, 2, \ldots\}$. The sum is a countable sum of
nonnegative measures of total mass $\epsilon \sum_{k} (1 - \epsilon)^k = 1$, so
$\pi$ is a probability measure. Since $P = \epsilon\,\eta + (1 - \epsilon)\,Q$,
$(\eta Q^k) P = \epsilon\,\eta + (1 - \epsilon)\,\eta Q^{k+1}$ for every $k \ge
0$, and therefore
\begin{equation*}
  \pi P = \epsilon\,\eta \sum_{k=0}^{\infty} \epsilon (1 - \epsilon)^k
  + \epsilon \sum_{k=0}^{\infty} (1 - \epsilon)^{k+1}\,\eta Q^{k+1} = \pi .
\end{equation*}

If $\pi' P = \pi'$ for a probability measure $\pi'$, then
$\norm{\pi - \pi'}_{\mathrm{TV}} = \norm{\pi P - \pi' P}_{\mathrm{TV}}
\le (1 - \epsilon)\,\norm{\pi - \pi'}_{\mathrm{TV}}$, which holds only if
$\norm{\pi - \pi'}_{\mathrm{TV}} = 0$ since $1 - \epsilon < 1$, so $\pi' = \pi$.
\item \emph{The bound.} The contraction of step~3 compares two probability
measures, while the bound~\eqref{eq:tvbound} compares the law of the chain
started at the state $\xv_0$ with $\pi$. The initial state is therefore
written as a probability measure, the Dirac measure $\delta_{\xv_0}$ at
$\xv_0$, the probability distribution concentrated at the one state
$\xv_0$, with $\delta_{\xv_0}(E) = 1$ if $\xv_0 \in E$ and
$\delta_{\xv_0}(E) = 0$ otherwise. The law of the chain after $n$ steps from
$\xv_0$ is then $(\delta_{\xv_0} P^n)(E) = P^n(\xv_0, E)$. Let
$\nu_1 = \delta_{\xv_0}$ and $\nu_2 = \pi$. By $n$ applications of the contraction of step~3,
\begin{equation*}
  \begin{aligned}
    \norm{P^n(\xv_0, \cdot) - \pi}_{\mathrm{TV}}
      &= \norm{\nu_1 P^n - \nu_2 P^n}_{\mathrm{TV}} \\
      &\le (1 - \epsilon)^n \norm{\delta_{\xv_0} - \pi}_{\mathrm{TV}} \\
      &\le (1 - \epsilon)^n,
  \end{aligned}
\end{equation*}
since the total variation distance between two probability measures is at
most one. The law of the chain therefore converges to $\pi$ in total
variation from every initial state,
$\lim_{n \to \infty} \norm{P^n(\xv_0, \cdot) - \pi}_{\mathrm{TV}} = 0$ for
every $\xv_0 \in \Rset^5$, and the bound $(1 - \epsilon)^n$ on the distance
is the same for every $\xv_0$. A Markov chain with a stationary distribution
$\pi$ is called uniformly ergodic if $\norm{P^n(\xv_0, \cdot) - \pi}_{\mathrm{TV}}$
is bounded by a finite multiple of $\mu^n$, $n \in \{1, 2, \ldots\}$, for
some $\mu < 1$ and every $\xv_0$~\cite[Sec.~3.3, p.~35]{roberts2004}.
For a Markov chain whose entire state space is small, with the $n_0$ and
$\epsilon$ of the definition of step~2, Theorem~8 of~\cite{roberts2004} states
\begin{equation*}
  \norm{P^n(\xv_0, \cdot) - \pi}_{\mathrm{TV}} \le (1 - \epsilon)^{\lfloor n/n_0 \rfloor},
\end{equation*}
where $\lfloor n/n_0 \rfloor := \max\{k \in \{0, 1, \ldots\} : k n_0 \le n\}$ is
the number of complete blocks of $n_0$ steps among the $n$ steps, and each
complete block gives the two coupled chains one chance, of probability
$\epsilon$, to meet. At $n_0 = 1$, $\lfloor n/n_0 \rfloor = n$ and the bound of Theorem~8
is given by~\eqref{eq:tvbound}. Roberts and Rosenthal prove Theorem~8 by a coupling
argument~\cite[Sec.~4.3, p.~44]{roberts2004} while the proof above
reaches~\eqref{eq:tvbound} by the contraction of Proposition~3(d)
of~\cite[p.~28]{roberts2004} applied to the split kernel.

\end{enumerate}

The chain~\eqref{eq:kernel} therefore has the unique stationary distribution
$\pi$, and the total variation bound~\eqref{eq:tvbound} holds for every $\xv_0 \in \Rset^5$ and every $n
\ge 1$. The chain is uniformly ergodic, since the bound~\eqref{eq:tvbound}
derived in step~4 is the defining inequality with the multiple equal to one
and $\mu = 1 - \epsilon$.

\end{proof}

\subsubsection{Varying Input}
With a variable input $\uv$, the uniform ergodicity of Theorem~\ref{thm:ergodic}
is not applicable. The kernel~\eqref{eq:kernel} changes with $\uv$, hence the
chain is time-inhomogeneous, and a stationary distribution is undefined. The
minorization of step~2 nevertheless holds for every value of $\uv$ with the same
$\epsilon$, because $\uv$ enters $g$ only through $\yv - \uv$, so that a change
of $\uv$ translates $g$ and leaves its integral unchanged. Two chains started at
different states and driven by the same input sequence therefore approach each
other in total variation, and the bound $(1 - \epsilon)^n$ of~\eqref{eq:tvbound}
holds for the distance between their laws after $n$ steps. The initial state is
still forgotten, although no stationary distribution is approached.

\subsubsection{Value of the Minorization Constant}
The bound~\eqref{eq:tvbound} is overly conservative for an estimate of
the number of steps to stationarity. At the three values of the
contralateral inhibition of Gattuso et al.~\cite{gattuso2025}, $\Ic = 0$,
$-0.015$, and $-0.025$, the bound $R_{\mathrm{b}} = 10\sqrt{5}\,\norm{\Wm}_2$
is $19.2$, $18.9$, and $19.0$. Because $g$ is a radial function of
$\yv - \uv$, its integral over $\Rset^5$ in spherical coordinates is a
function of $R_{\mathrm{b}}$ alone,
\begin{align*}
  \epsilon = \tfrac{1}{3}\Bigl[&(3 + 6R_{\mathrm{b}}^2 + R_{\mathrm{b}}^4)
  \operatorname{erfc}\bigl(R_{\mathrm{b}}/\sqrt{2}\bigr) \\
  &- \sqrt{2/\pi}\,R_{\mathrm{b}}\,(5 + R_{\mathrm{b}}^2)\,
  e^{-R_{\mathrm{b}}^2/2}\Bigr],
\end{align*}
where $\operatorname{erfc}$ is the complementary error function. At the
three values of $\Ic$ shown above $\epsilon$ is
$1.2 \times 10^{-86}$, $3.5 \times 10^{-84}$, and $8.9 \times 10^{-85}$,
respectively. The gap between the theoretical rate of convergence and the
measured one is due to two features of the minorization.
By step~1,
$g(\yv) = \inf_{\norm{\mathbf{m} - \uv}_2 \le R_{\mathrm{b}}}
\phi(\yv - \mathbf{m}) \le \phi\bigl(\yv - \mathbf{m}(\xv)\bigr)$ for
every $\xv, \yv \in \Rset^5$, since
$\norm{\mathbf{m}(\xv) - \uv}_2 \le R_{\mathrm{b}}$, so
\begin{equation*}
  \epsilon = \int_{\Rset^5} g(\yv)\,d\yv
  \le \int_{\Rset^5} \inf_{\xv \in \Rset^5}
  \phi\bigl(\yv - \mathbf{m}(\xv)\bigr)\,d\yv,
\end{equation*}
the mass common to the next-step densities of all states. The mass is
set by the two most distant means, which lie $2R_{\mathrm{b}}$, about 38
standard deviations, apart. Moreover, the minorization uses only the
overlap of the process noise densities and none of the convergence of the
noise-free reference model to each attractor at the rate $\rho$ of
Table~\ref{tab:fixed}. That convergence is the mechanism underlying the rate
measured in Section~\ref{subsec:rate}.

\subsection{Rate of Convergence}

\subsubsection{Positive Harris Chain and Contraction}

\begin{proposition}[Positive Harris Chain]
\label{prop:harris}
Let $\uv$ be the constant input of~\eqref{eq:ref_model}, $P$ the
kernel~\eqref{eq:kernel}, $\pi$ the stationary distribution of
Theorem~\ref{thm:ergodic}, and $\operatorname{Leb}$ the Lebesgue measure
on $\mathcal{B}(\Rset^5)$, so that $\operatorname{Leb}(E)$ is the volume
of the Borel set $E$. Let $\Pop(\,\cdot \mid \xv_0)$ be the probability
measure of the chain~\eqref{eq:kernel} started at $\xv_0$, the measure on
the sequences $(\xv_1, \xv_2, \ldots)$ whose finite-dimensional
distributions are determined by the kernel through the recursion
\begin{equation*}
  \begin{aligned}
    &\Pop(\xv_1 \in E_1 \mid \xv_0) = P(\xv_0, E_1), \\
    &\Pop(\xv_1 \in E_1, \ldots, \xv_n \in E_n \mid \xv_0) \\
    &\quad = \int_{E_1} P(\xv_0, d\xv_1)\,
      \Pop(\xv_2 \in E_2, \ldots, \xv_n \in E_n \mid \xv_1)
  \end{aligned}
\end{equation*}
for $n \in \{2, 3, \ldots\}$ and
$E_1, \ldots, E_n \in \mathcal{B}(\Rset^5)$~\cite[Theorem~3.4.1]{meyn1993}.
Let $\mathds{1}_E(\xv) = 1$ if $\xv \in E$ and $\mathds{1}_E(\xv) = 0$
otherwise, so that $\sum_{k=1}^{\infty} \mathds{1}_E(\xv_k)$ is the number
of visits of the chain to $E$.
For every $E \in \mathcal{B}(\Rset^5)$ with $\operatorname{Leb}(E) > 0$
and every $\xv_0 \in \Rset^5$,
\begin{equation*}
  P(\xv_0, E) > 0
  \quad \text{and} \quad
  \Pop\Bigl(\,\sum_{k=1}^{\infty} \mathds{1}_E(\xv_k) = \infty
  \Bigm| \xv_0\Bigr) = 1,
\end{equation*}
and the chain~\eqref{eq:kernel} is a positive Harris
chain~\cite[Sec.~10.1]{meyn1993} whose maximal irreducibility measure is
equivalent to $\operatorname{Leb}$.
\end{proposition}
\begin{proof}
By step~2 of the proof of Theorem~\ref{thm:ergodic},
$P(\xv, E) \ge \epsilon\,\eta(E)$ for every $\xv \in \Rset^5$ and every
$E \in \mathcal{B}(\Rset^5)$, and $\eta(E) > 0$ whenever
$\operatorname{Leb}(E) > 0$, since $\eta$ has the density $g/\epsilon > 0$
on $\Rset^5$. Hence $P(\xv_0, E) > 0$, and the chain is
$\eta$-irreducible~\cite[Sec.~4.2.1]{meyn1993}. By Proposition~4.2.2
of~\cite{meyn1993}, its maximal irreducibility measure $\psi$ is
equivalent to
\begin{equation*}
  \psi'(E) := \sum_{n=0}^{\infty} 2^{-(n+1)}\,(\eta P^n)(E).
\end{equation*}
Here $\eta P^0 := \eta$ and $\eta P^n := (\eta P^{n-1})\,P$ for
$n \in \{1, 2, \ldots\}$, so that $\eta P^n$ is the distribution of the state
after $n$ steps of the chain whose initial state is drawn from $\eta$.
Every $\eta P^n$, $n \in \{0, 1, \ldots\}$, has a density greater than zero
on $\Rset^5$, because the density $g/\epsilon$ of $\eta$ and the density
$\phi(\cdot - \mathbf{m}(\xv))$ of every $P(\xv, \cdot)$ are greater than
zero on $\Rset^5$. Therefore
$\psi(E) > 0$ if and only if $\operatorname{Leb}(E) > 0$. For such a set,
$P(\xv, \Rset^5 \setminus E) = 1 - P(\xv, E) \le 1 - \epsilon\,\eta(E)$
for every $\xv \in \Rset^5$. By the recursion that defines $\Pop$, with
$E_1 = \cdots = E_n = \Rset^5 \setminus E$, and induction on $n$,
\begin{equation*}
  \Pop(\xv_1 \notin E, \ldots, \xv_n \notin E \mid \xv_0)
  \le [1 - \epsilon\,\eta(E)]^n
\end{equation*}
for every $\xv_0 \in \Rset^5$ and every $n \in \{1, 2, \ldots\}$. The bound tends to
zero as $n \to \infty$, so
$\Pop\bigl(\sum_{k=1}^{\infty} \mathds{1}_E(\xv_k) \ge 1 \bigm| \xv_0\bigr) = 1$
for every $\xv_0 \in \Rset^5$, in particular for every $\xv_0 \in E$, and by
Proposition~9.1.1 of~\cite{meyn1993} the probability of infinitely many
visits equals it,
$\Pop\bigl(\sum_{k=1}^{\infty} \mathds{1}_E(\xv_k) = \infty \bigm| \xv_0\bigr)
= 1$
for every $\xv_0 \in \Rset^5$. Every $E$ with $\psi(E) > 0$ is therefore
Harris recurrent, and so is the chain~\cite[Ch.~9]{meyn1993}. By step~3
of the proof of Theorem~\ref{thm:ergodic}, $\pi P = \pi$, so the
$\psi$-irreducible chain is positive~\cite[Ch.~10]{meyn1993} and, being
Harris recurrent, a positive Harris chain~\cite[Sec.~10.1]{meyn1993}.
\end{proof}

By the law of large numbers for positive Harris
chains~\cite[Theorem~17.0.1]{meyn1993}, the time average of every bounded
function of the state converges with probability one, from every initial
state, to its expectation under $\pi$. The basin occupancies of
Section~\ref{sec:realization} are therefore estimates, from one run of
the reference model, of the probabilities of its basins under $\pi$. The
left-right mirror and the sign flip of Section~\ref{sec:fixed} map the
attractors of the reference model onto one another, and they leave the law of
the process noise unchanged. The stationary distribution $\pi$ is unique, so
$\pi$ is unchanged by both, and these probabilities are equal for the
attractors: a half each at $\Ic = 0$ and $-0.015$, and a quarter each at
$-0.025$. Over the 20 runs of Section~\ref{subsec:dwell} at each value of $\Ic$,
the basin occupancies of walk and stop lie between \SI{46}{\percent} and
\SI{54}{\percent} at $\Ic = 0$ and between \SI{47}{\percent} and
\SI{53}{\percent} at $\Ic = -0.015$, those of the four asymmetric attractors
between \SI{23}{\percent} and \SI{27}{\percent} at $\Ic = -0.025$, and those of
the saddles are zero.

The rate at which the law of the state approaches $\pi$ is a separate question.
Finding this rate by contraction analysis requires a constant metric in which
the noise-free reference model contracts on $\Rset^5$, and
Proposition~\ref{prop:noglobal} shows that no such metric exists.

Let $\Theta \in \Rset^{5 \times 5}$ be constant and invertible, and
$M = \Theta^{\mathrm{T}}\Theta$. The matrix $M$ is symmetric and
positive definite, and it is called the
metric~\cite[Sec.~3.1]{lohmiller1998}. The magnitude of a displacement
$\delta\xv$ measured in the metric $M$ is
$\sqrt{\delta\xv^{\mathrm{T}} M\,\delta\xv} = \norm{\Theta\,\delta\xv}_2$,
the magnitude of $\Theta\,\delta\xv$. One step of the noise-free
reference model maps the displacement $\delta\xv$ between two neighboring
states to $\Jm\,\delta\xv$, and the displacement $\Theta\,\delta\xv$ in
the coordinates of the metric to
$\Theta\,\Jm\,\delta\xv = (\Theta\,\Jm\,\Theta^{-1})\,\Theta\,\delta\xv$.
The generalized Jacobian $\Theta\,\Jm(\xv)\,\Theta^{-1}$ is therefore the Jacobian of the step in those coordinates, and the map is contracting in
the metric $M$ on a region if its largest singular value $\sigma_{\max}\bigl(\Theta\,\Jm(\xv)\,\Theta^{-1}\bigr)$ is uniformly below
one on the region~\cite[Sec.~5, Definition~3]{lohmiller1998}.

\begin{proposition}[Nonexistent Global Contraction Metric]
\label{prop:noglobal}
For every $\Ic \in \Rset$ there is no invertible $\Theta$ such that
$\sigma_{\max}\bigl(\Theta\,\Jm(\xv)\,\Theta^{-1}\bigr) < 1$ for every
$\xv \in \Rset^5$.
\end{proposition}
\begin{proof}
The proof shows that the largest singular value of the generalized Jacobian
exceeds one at the origin for every invertible $\Theta$, so no invertible
$\Theta$ satisfies the inequality of the proposition at every state.
Let $\rho(\Jm)$ be the spectral radius of
$\Jm$~\cite[Eq.~(7.1.1), p.~349]{golub2013}, the quantity tabulated as
$\rho$ in Table~\ref{tab:fixed} at the fixed points of the noise-free
reference model. In step~1 the largest singular value of the
generalized Jacobian is bounded below, for every state $\xv$ and every
invertible $\Theta$, by the spectral radius $\rho\bigl(\Jm(\xv)\bigr)$,
which does not depend on $\Theta$. In step~2 the spectral radius is
evaluated at the origin, the one state at which it has a closed form,
and shown to exceed one at every $\Ic$.
\begin{enumerate}
\item \emph{Lower bound on the largest singular value.} For every
$\xv \in \Rset^5$ and every invertible $\Theta$,
\begin{equation*}
  \sigma_{\max}\bigl(\Theta\,\Jm(\xv)\,\Theta^{-1}\bigr)
  \ge \rho\bigl(\Theta\,\Jm(\xv)\,\Theta^{-1}\bigr)
  = \rho\bigl(\Jm(\xv)\bigr),
\end{equation*}
since $\rho(B) \le \sigma_{\max}(B)$ for every square matrix
$B$~\cite[Sec.~7.1.6, p.~355]{golub2013} and similar matrices have the
same eigenvalues~\cite[Sec.~7.1.1, p.~349]{golub2013}. The map is
therefore contracting in the metric $M$ on a region only where
$\rho\bigl(\Jm(\xv)\bigr) < 1$.
\item \emph{The spectral radius at the origin.} At the origin
$\Dm(\mathbf{0}) = a'(0)\,\Idm$, so by~\eqref{eq:jac}
$\Jm(\mathbf{0}) = a'(0)\,\Wm$ and
$\rho\bigl(\Jm(\mathbf{0})\bigr) = a'(0)\,\max_{i} \abs{\lambda_i(\Wm)}$.
By~\eqref{eq:specW}, $A + \Ic + \sqrt{\Ic^2 + 4\Is^2}$ is an eigenvalue
of $\Wm$, and $\sqrt{\Ic^2 + 4\Is^2} > \abs{\Ic} \ge -\Ic$ since
$\Is \ne 0$, so
\begin{equation*}
  \rho\bigl(\Jm(\mathbf{0})\bigr)
  \ge a'(0)\,\bigl(A + \Ic + \sqrt{\Ic^2 + 4\Is^2}\bigr)
  > a'(0)\,A = 1
\end{equation*}
for every $\Ic \in \Rset$, with $a'(0)\,A = 1$ from
Section~\ref{sec:models}.
\end{enumerate}
By steps~1 and~2,
$\sigma_{\max}\bigl(\Theta\,\Jm(\mathbf{0})\,\Theta^{-1}\bigr) > 1$ for
every invertible $\Theta$, so no invertible $\Theta$ satisfies
$\sigma_{\max}\bigl(\Theta\,\Jm(\xv)\,\Theta^{-1}\bigr) < 1$ at every
$\xv \in \Rset^5$.
\end{proof}

\paragraph*{Extension to State- and Time-Varying Metrics}
For $\uv = \mathbf{0}$, Proposition~\ref{prop:noglobal} extends to metrics
that depend on the state and on time. Lohmiller and Slotine define a
contraction region of a discrete-time system with respect to a uniformly
positive definite metric $M(\xv_k, k) = \Theta(\xv_k, k)^{\mathrm{T}}
\Theta(\xv_k, k)$ through the discrete generalized Jacobian
$F_k = \Theta(\xv_{k+1}, k+1)\,\Jm(\xv_k)\,\Theta(\xv_k, k)^{-1}$, in which
the two factors $\Theta$ are evaluated at successive states and
times~\cite[Sec.~5, Eq.~(30), Definition~3]{lohmiller1998}. At
$\uv = \mathbf{0}$ the origin is a fixed point of the noise-free reference
model, since $a(0) = 0$, and along the trajectory $\xv_k = \mathbf{0}$ the
two factors are evaluated at the same state. If $\Theta$ depends on the
state only, $F_k = \Theta(\mathbf{0})\,\Jm(\mathbf{0})\,\Theta(\mathbf{0})^{-1}$,
and by steps~1 and~2 of the proof $\sigma_{\max}(F_k) \ge
\rho\bigl(\Jm(\mathbf{0})\bigr) > 1$. If $\Theta$ depends also on time, the
product of the generalized Jacobians along the origin is
\begin{equation*}
  F_{n-1} \cdots F_0
  = \Theta(\mathbf{0}, n)\,\Jm(\mathbf{0})^n\,\Theta(\mathbf{0}, 0)^{-1}
\end{equation*}
for $n \in \{1, 2, \ldots\}$. Let $\alpha > 0$ be the constant of the
uniform positive definiteness, $M(\xv, k) - \alpha\,\Idm$ positive
semidefinite for every $\xv$ and $k$, so that
$\sigma_{\max}\bigl(\Theta(\xv, k)^{-1}\bigr) \le \alpha^{-1/2}$. If
$\sigma_{\max}(F_k) < 1$ for every $k$, then, since $\sigma_{\max}$ is
submultiplicative,
\begin{equation*}
  \rho\bigl(\Jm(\mathbf{0})\bigr)^n
  \le \sigma_{\max}\bigl(\Jm(\mathbf{0})^n\bigr)
  < \alpha^{-1/2}\,\sigma_{\max}\bigl(\Theta(\mathbf{0}, 0)\bigr)
\end{equation*}
for every $n$, which contradicts $\rho\bigl(\Jm(\mathbf{0})\bigr) > 1$ as
$n \to \infty$. For a constant $\uv \ne \mathbf{0}$ the origin is not a
fixed point, and the argument is not applicable.
Proposition~\ref{prop:noglobal} as stated, for a constant $\Theta$ and
every constant $\uv$, is the more general result in $\uv$, since $\Jm$
does not depend on $\uv$.

\subsubsection{Synchronous Coupling}
\label{subsec:rate}
The rate of convergence of the law of the state to $\pi$ is measured by
a synchronous coupling of two copies of the chain~\eqref{eq:kernel}, each
copy a separate run of the chain. In
the first phase of the measurement the two copies, both started at
$\xv_0 = \mathbf{0}$, are run under independent process noise sequences for
\SI{20}{\second}, longer than the time needed for a decay by the factor
$e^{-16} \approx 10^{-7}$ at the slowest rate reported below, so that the effect
of the common initial state has decayed at the end of the phase. In the second
phase, the two copies are run under the same process noise sequence, and their
distance is recorded at every step. The fit window of the decay rate is
from \SI{1}{\second} to \SI{4}{\second} after the switch to the shared
process noise input, and the phase lasts \SI{8}{\second}, so that the decay is
observed for \SI{4}{\second} beyond the end of the window. The measurement
is repeated, each time on a pair of copies under new process noise
sequences. Let the coupling distance $d_n$ be the Euclidean distance between
the states of the two
copies $n$ steps after the switch to the shared process noise input, averaged over the pairs, and $f$ the mean of $d_n$ from
\SI{7}{\second} to \SI{8}{\second} after the switch. The rates below are from \num{2000} pairs, and
Fig.~\ref{fig:coupling} shows $d_n$ over 200 pairs, 10 in each of the 20
instances of Section~\ref{sec:models}, for both systems under the same
process noise sequences.
Let $\xv_1$ and $\xv_2$ be the states of the two copies at the switch.
By the coupling characterization of the Wasserstein
distance~\cite[Sec.~2, Wasserstein metric, item~4]{gibbs2002}, the mean distance between the copies
after $n$ steps is an upper bound on the Wasserstein distance between
$P^n(\xv_1, \cdot)$ and $P^n(\xv_2, \cdot)$. The states at the switch
are sampled from the law $\nu$ of the state at the end of the first
phase, so $d_n$, the mean over the pairs, is an upper bound on the
average under $\nu$ of the Wasserstein distance between
$P^n(\xv_1, \cdot)$ and $\nu P^n$. With $\nu = \pi$ this is the average
under $\pi$ of the Wasserstein distance between $P^n(\xv_1, \cdot)$ and
$\pi$. The decay rate is the least-squares slope of $\log(d_n - f)$ over the fit window, and it is \SI{0.83}{\per\second} at
$\Ic = 0$, \SI{1.45}{\per\second} at $-0.015$, and \SI{1.20}{\per\second}
at $-0.025$, with the 16th and 84th percentiles of a
bootstrap over the pairs within $\pm 0.06$ of each rate. At the baseline value the e-folding time of the distance is
therefore \SI{0.69}{\second}. The same process noise sequence drives the two copies,
and they are synchronized although the noise-free reference model is
multistable. The decay is consistent with the two copies entering the basin of the same attractor, near which the noise-free reference model is
contracting at the rate $\rho$ of Table~\ref{tab:fixed}.

\subsection{Dwell Times and Density of the State}
\label{subsec:dwell}

The dwell times near the attractors are measured on 20 runs of the
noise-driven reference model at each of the three values of $\Ic$, under
different process noise sequences, each run of \SI{2000}{\second} after a warm-up
of \SI{4}{\second}, at $\uv = \mathbf{0}$. A dwell is the time
from an entry of the state into the ball of radius $1.1$ about an
attractor, within the basin of that attractor, to its first entry into
the ball of another attractor. The radius is half the smallest distance
between two fixed points, $2.162$ at $\Ic = -0.025$, rounded up, and the
dwell is the residence time of the milestoning process with these balls
as core sets~\cite[Sec.~II-B, Eq.~(1), p.~204105-3]{schuette2011}.
The first and the last interval of a run are cut short by the ends of the
run and are dropped. Hancock et al.~\cite[p.~14]{hancock2025} describe the
dwell time of noise-driven switching between attractors as exponential under
standard assumptions on the noise, and the geometric distribution is its
counterpart in steps of $h$. Table~\ref{tab:dwell} lists the number of
dwells, their mean, the shape of a gamma fit, and the Kolmogorov distance to
the geometric distribution of the same mean. The distance measures the
departure of the dwells from the geometric distribution, and the shape gives
the direction of the departure, one for the geometric distribution, above one
for a deficit of short dwells, and below one for an excess. The brackets enclose
the central \SI{95}{\percent} interval of the shape under the geometric
hypothesis, and the parentheses the critical value of the distance, exceeded by
\SI{5}{\percent} of geometric samples of the same size. The dwells pass this
comparison, called the geometric test, at $\Ic = -0.015$ and $-0.025$ and fail
it at $\Ic = 0$, where the distance is above its critical value and the shape
is above its \SI{95}{\percent} interval.
The state crosses the boundaries of the basins several times a second, and the
dwell is therefore defined with balls about the attractors. The state remains
in one basin for \SI{0.46}{\second}, \SI{0.33}{\second}, and
\SI{0.16}{\second} on average at $\Ic = 0$, $-0.015$, and $-0.025$, and after
about a third of its entries into a basin it leaves at the next step. The dwell
depends strongly on the radius of the balls. At a radius of $2.5$ the mean
dwell at these values is \SI{7.2}{\second}, \SI{6.7}{\second}, and
\SI{1.7}{\second}, the shape of the gamma fit is $1.82$, $1.62$, and $0.78$,
and the dwells fail the geometric test at all three.

\begin{table}[t]
\caption{Dwells of the Reference Model Within Radius $1.1$ of the
Attractors, Pooled Over the 20 Runs at Each Value of $\Ic$}
\label{tab:dwell}
\centering
\footnotesize
\setlength{\tabcolsep}{4pt}
\renewcommand{\arraystretch}{1.2}
\begin{tabular}{|S[table-format=-1.3, mode=math]|r|r|c|c|}
\hline
{$\Ic$} & \textbf{Dwells} & \textbf{Mean (\si{\second})} &
\begin{tabular}[c]{@{}c@{}}\textbf{Gamma shape}\\\textbf{[interval]}\end{tabular} &
\begin{tabular}[c]{@{}c@{}}\textbf{Kolmogorov}\\\textbf{distance (critical)}\end{tabular} \\
\hline
0        &  933 & 40.5 & 1.21 [0.94, 1.09] & 0.043 (0.035) \\
\hline
-0.015   &  471 & 76.9 & 1.11 [0.90, 1.13] & 0.030 (0.049) \\
\hline
-0.025   & 1744 & 22.2 & 1.05 [0.96, 1.06] & 0.022 (0.025) \\
\hline
\end{tabular}
\end{table}

\begin{figure}[t]
\centering
\includegraphics{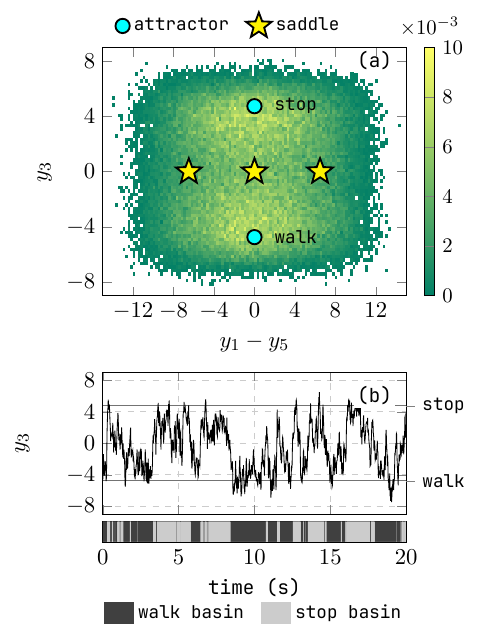}
\caption{Noise-driven reference model at $\Ic = -0.015$ over one run of
\SI{2000}{\second}: (a) density of the output in the coordinates of
Fig.~\ref{fig:bifurcation}, with the attractors and the saddles of
Table~\ref{tab:fixed}; (b) the activity $y_3$ of the stop unit over the
first \SI{20}{\second} of the run, with the basin of the noise-free flow
at each step.}
\label{fig:density}
\end{figure}

\begin{figure}[t]
\centering
\includegraphics[width=\columnwidth]{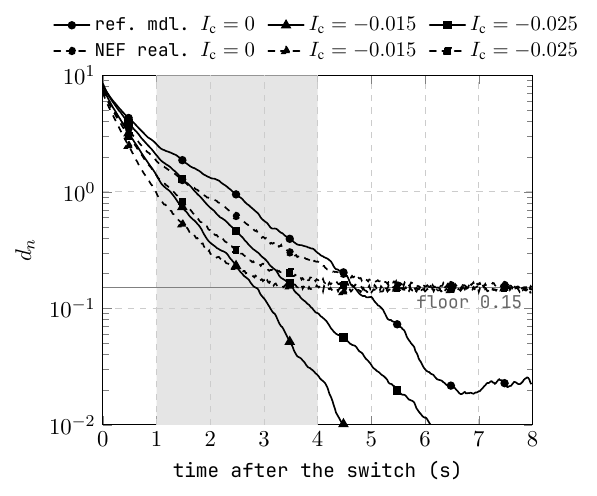}
\caption{Mean Euclidean distance $d_n$ between two copies of each system
under one process noise sequence, $n$ steps after the switch, pooled over the 20
instances and 10 pairs per instance: the reference model (ref.\ mdl., solid) and
the NEF realization (NEF real., dashed) at the three published values of
$\Ic$. The band is the fit window of the decay rate, from \SI{1}{\second} to
\SI{4}{\second} after the switch, and the thin line is the spike-noise
floor of the NEF realization.}
\label{fig:coupling}
\end{figure}

Fig.~\ref{fig:density} shows the density of the output of one run at
$\Ic = -0.015$ in the coordinates of Fig.~\ref{fig:bifurcation}, and
the first \SI{20}{\second} of the run. The density is one plateau from the
walk state to the stop state. Averaged within $1$ of each point, it is
$6.1 \times 10^{-3}$ at walk, $6.3 \times 10^{-3}$ at stop,
$5.0 \times 10^{-3}$ at the origin and $3.0 \times 10^{-3}$ at the turn
saddles. The state lies within $1.1$ of an attractor for
\SI{0.04}{\percent} of the run and within $2.5$ for \SI{2.3}{\percent},
at a median distance of $6.2$ from the nearest attractor, and the basin of
the noise-free flow changes 83 times in the \SI{20}{\second} of
panel~(b), against 60 times in the median window of the run.

The reference model under its published process noise is a noise-driven
switching system in the sense of Hancock et al.~\cite[p.~14]{hancock2025}, and not a system at rest at an attractor. At the baseline value the state
spends \SI{2.3}{\percent} of the time in a ball of radius $2.5$ about an
attractor and the rest in switches between the attractors. In the
coordinates of Fig.~\ref{fig:density} the probability density of the
output forms two hills centered near the walk state and the stop state,
separated by a valley at the origin where the density is lower by about
a fifth. The state therefore crosses the valley between
the two hills rather than resting on one of them. The dwells near the
attractors pass the geometric test at the baseline and offset-search values of
$\Ic$ and therefore exhibit the signature of noise-driven switching. At
$\Ic = 0$
the dwells show a deficit of short dwells. This section extends the analysis
of Gattuso et al.~\cite[p.~6 and SI Appendix, p.~19]{gattuso2025} from the
linearization at the origin under infinitesimal process noise to the nonlinear
model under their published process noise. The network has a unique stationary
distribution,
reached from every initial state (Theorem~\ref{thm:ergodic}), and its
behavior is the noise-driven switching between the attractors of
Section~\ref{sec:fixed}, with the rate of convergence, the dwell times,
and the probability density of the output measured in this section as
properties of the model (Proposition~\ref{prop:harris}). The dynamics of
the NEF realization are compared with those of the reference model in
Section~\ref{sec:realization}.

 \section{Fixed Points, Ergodicity, and Convergence of the NEF Realization}
\label{sec:realization}

\subsection{Fixed Points}
\label{subsec:nef_fixed}

The decoded functions $\ahatv$ of an instance are fixed when its decoders
are computed. Under the no-odor condition they define the deterministic
system $\tau\,\dot{\rv} = -\rv + \Wm\,\ahatv(\rv)$, the first-order lag
of~\eqref{eq:nengo} with $\yv = \ahatv(\rv)$. Its fixed points, the
solutions of $\rv^\ast = \Wm\,\ahatv(\rv^\ast)$, are called the fixed
points of the NEF realization. They are computed from the decoded
functions alone. Every run of Sections~\ref{subsec:occupancy}
and~\ref{subsec:nef_coupling} carries the held-sample noise and the spike
noise. The Jacobian of the map
$\rv \mapsto \Wm\,\ahatv(\rv)$ at the state $\rv$ is
\begin{equation}
  \hat{\Jm}(\rv) = \Wm\,\hat{\Dm}(\rv), \quad
  \hat{\Dm}(\rv) = \operatorname{diag}\bigl(\ahat_1'(r_1), \ldots, \ahat_5'(r_5)\bigr),
  \label{eq:jac_nef}
\end{equation}
and a fixed point $\rv^\ast$ in a neighborhood of which $\ahatv$ is smooth is
stable if
$\operatorname{Re}\lambda_i\bigl(\tau^{-1}[\hat{\Jm}(\rv^\ast) - \Idm]\bigr) < 0$,
$i \in \{1, 2, \ldots, 5\}$~\cite[Theorem~1.5, p.~22]{kuznetsov1998}.
The proof of Proposition~\ref{prop:real} holds with any positive definite
diagonal matrix in place of $\Dm(\xv)$, so wherever
$\hat{\Dm}(\rv^\ast) \succ 0$ the eigenvalues of $\hat{\Jm}(\rv^\ast)$ are
real and the condition reduces to
$\lambda_{\max}\bigl(\hat{\Jm}(\rv^\ast)\bigr) < 1$, the test of
Section~\ref{sec:fixed}.

The census of Section~\ref{sec:fixed} is run on
$\rv = \Wm\,\ahatv(\rv)$ in each instance of
Section~\ref{sec:models} at each published value of $\Ic$, from the same
number of starts and with the same residual tolerance, and roots at a distance
below $10^{-4}$ from one another are counted as one fixed point.
For each fixed point found, the
existence of exactly one fixed point in a cube $X \subset \Rset^5$ of
half-width between $2^{-50}$ and $2^{-20}$ centered
at the computed root is verified with the interval arithmetic of
Mathematica\footnote{Mathematica 15.0.1 is a technical computing system by
Wolfram Research. \url{https://www.wolfram.com/mathematica/}, retrieved
27-Oct-2026.} by the Krawczyk test~\cite[Theorems~8.2 and~8.3, pp.~116
and~117]{moore2009}. In Nengo the tuning curve of a LIF neuron is
\begin{equation*}
  \rho(s) =
  \begin{cases}
    0, & s \le 1, \\
    \bigl[\tau_{\mathrm{ref}} + \tau_{\mathrm{RC}}
      \ln\bigl(1 + 1/(s - 1)\bigr)\bigr]^{-1}, & s > 1,
  \end{cases}
\end{equation*}
where the input current $s$ of the neuron is an affine function of the
pre-activation and $s = 1$ at the threshold of the tuning curve. The firing
rate $\rho$ is continuous and its slope is unbounded at the threshold, so the
tuning curve is smooth everywhere except at its threshold. For each unit
$j$, the side of $X$ along the
pre-activation $r_j$ contains no threshold of the tuning curve of a neuron
of the ensemble of unit $j$, so $\ahatv$ is smooth on $X$, and the slopes
of the decoded functions are bounded below on $X$ by a positive constant,
so $\hat{\Dm} \succ 0$ on $X$. Since $\Wm^{\mathrm{T}} = \Wm$, the
eigenvalues of $\hat{\Jm}$ are real on $X$ by the proof of
Proposition~\ref{prop:real}.
By Descartes' law of signs, exact for a polynomial whose roots are all
real~\cite[Theorem~2.33 and its proof, pp.~44 and~45, and Remark~2.38,
p.~47]{basu2006}, the number of eigenvalues above one then follows from the
signs of the coefficients of the characteristic polynomial of
$\hat{\Jm} - \Idm$, whose roots are $\lambda_i(\hat{\Jm}) - 1$,
$i \in \{1, 2, \ldots, 5\}$, and whose coefficients have constant signs on
$X$.

In each instance, the counterpart of a fixed point $\xv^\ast$ of the
reference model is the fixed point of the NEF realization with the same
stability as $\xv^\ast$ at the smallest Euclidean distance from $\xv^\ast$. Under this definition every fixed point of the reference model has a
counterpart in every instance by construction, so the existence of a
counterpart is not a result of the census. The distance of the counterpart from $\xv^\ast$ is computed from the census
and tabulated in Table~\ref{tab:fixed_nef}. Let $d_{\mathrm{ref}}$ be the
distance of a fixed point of the NEF realization from the nearest fixed
point of the reference model, of either stability, and $d_{\mathrm{att}}$ its
distance from the nearest attractor.

\begin{figure*}[t]
\centering
\includegraphics[trim=4pt 4pt 4pt 4pt]{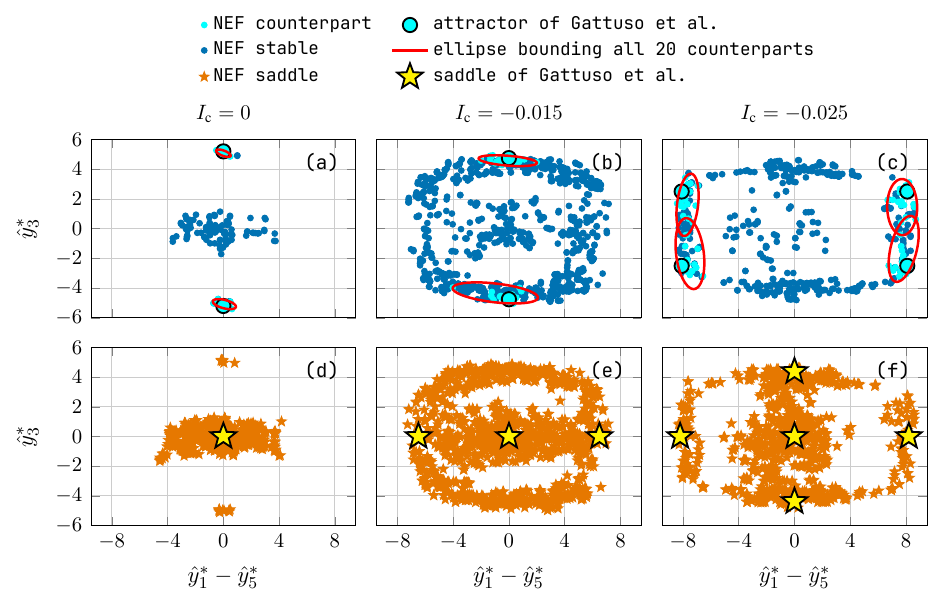}
\caption{Fixed points of the NEF realization over the 20 instances at
the three published values of $\Ic$, in the coordinates of
Fig.~\ref{fig:bifurcation}: (a) to (c) the stable fixed points, with the
counterparts of the attractors of the reference model and the ellipses
bounding all 20 counterparts of each, and (d) to (f) the saddles.}
\label{fig:nef_fixed_points}
\end{figure*}

Fig.~\ref{fig:nef_fixed_points} shows the fixed points of both systems in
the coordinates of Fig.~\ref{fig:bifurcation}, those of the NEF realization
at their decoded outputs $\hat{\yv}^\ast = \ahatv(\rv^\ast)$ and those of the
reference model at $\yv^\ast = \av(\xv^\ast)$.
Each attractor of the reference model has 20 counterparts, one per
instance. The L\"owner-John ellipse of the 20 counterparts, i.e., the
ellipse of least area that encloses them, bounds their scatter over the
instances.
Across the three columns of the figure only the value of $\Ic$ changes, since
in each instance the fixed points of every column are computed from the
same tuning curves. In Nengo the connections of a network are seeded before
its ensembles, and the network at $\Ic = 0$ has no contralateral connections,
so its ensembles, built from the same network seed, have tuning curves
different from those of the ensembles built at $\Ic \ne 0$. Panels (a) and
(d) therefore show the fixed points found at $\Ic = 0$ on the ensembles built
at $\Ic \ne 0$, 783 over the 20 instances against the 844 of
Table~\ref{tab:fixed_nef}.
The ellipses show the direction in which the counterparts scatter. At
$\Ic = 0$ every counterpart lies within a distance of $0.8$ of its attractor in
the plane
of the figure. At $\Ic = -0.015$ the ellipses of walk and stop are
elongated along the asymmetry $y_1 - y_5$, with semi-axes of $3.1$ and
$0.6$ at walk and of $2.1$ and $0.3$ at stop. The left-right asymmetry of
the counterparts of the two symmetric attractors is larger than at
$\Ic = 0$. Across the 20 instances, the median
$\abs{\hat{y}_1^\ast - \hat{y}_5^\ast}$ is $0.5$ at walk and $0.7$ at
stop, against $0.3$ and $0.1$ at $\Ic = 0$, and the largest is $4.0$ and
$2.0$, against $0.7$ and $0.5$. At
$\Ic = -0.025$ the four ellipses are elongated along $y_3$, with semi-axes
between $1.9$ and $2.4$ along $y_3$ and between $0.8$ and $1.1$ across,
toward the turn saddle that lies midway between the two attractors of one
side. In three of the 20 instances,
each side has stable fixed points at distances between $0.55$ and $0.83$ from
its turn
saddle and between $1.59$ and $2.83$ from the two attractors that the
reference model has on that side. In five of these six cases
one stable fixed point is the counterpart of both attractors. In these
three instances every stable fixed point has $d_{\mathrm{att}} > 1.59$. The
counterparts therefore
differ from the attractors in more than position. At the baseline value
their left-right asymmetry is larger than at $\Ic = 0$ in 16 of the 20
instances at walk and in 19 at stop, whereas walk and stop of the
reference model are symmetric at both values. At the offset-search value
the four attractors have four distinct counterparts in 17 of the 20
instances. In the other three, both attractors of a side have their
counterparts near the turn saddle, where these instances have stable
fixed points and the reference model a saddle.

The census finds between 8 and 87 fixed points per instance at $\Ic = 0$,
between 72 and 208 at $-0.015$, and between 42 and 127 at $-0.025$,
against the 3, 5, and 9 of the reference model. Between 7 and 208 fixed
points per instance have $d_{\mathrm{ref}} > 0.5$, and between 0 and 114 of
them are stable. The lower block of Table~\ref{tab:fixed_nef} lists these
three counts at each value of $\Ic$. Each entry is the lower median of the
20 counts, i.e., the 10th smallest, followed in brackets by the smallest and
the largest. The lower median of the number of fixed points found is 32, 121,
and 76 at $\Ic = 0$, $-0.015$, and $-0.025$. At most 12 of the fixed points
found in an instance have $d_{\mathrm{ref}} \le 0.5$, and the lower median of
the number of stable fixed points with $d_{\mathrm{ref}} > 0.5$ is 5, 53, and
27 at the three values of $\Ic$.
The saddles have between one and four eigenvalues above
one, and the lower bound on the slopes of the decoded functions over the
cubes is $0.778$. Across the 20 instances, the median distance of the
counterpart of each attractor of Table~\ref{tab:fixed} is between $0.4$
and $1.0$, and the largest distance is $3.23$. For each fixed point
$\xv^\ast$ of the reference model in Table~\ref{tab:fixed_nef}, the nearest
fixed point of the NEF realization has the stability of $\xv^\ast$ in all
20 instances at $\Ic = 0$ and in between 7 and 19 at the other two
values, as listed in the last column.
At $\Ic = -0.025$ the fixed point nearest to
the turn saddle is stable in 13 of the 20 instances.

The index of a fixed point $\rv^\ast$ verified above is
$\iota(\rv^\ast) = \operatorname{sgn}\det\bigl(\Idm -
\hat{\Jm}(\rv^\ast)\bigr)$~\cite[Lemma~4, p.~37]{milnor1997}. Over the fixed
points of a complete census,
$\sum \iota(\rv^\ast) = 1$~\cite[Lemma~3, p.~36]{milnor1997}. The check of
this sum is called the completeness test, and 58 of the 60 censuses of the
NEF realization fail it. The fixed
points of an instance are the zeros of the vector field
$\rv - \Wm\,\ahatv(\rv)$. The firing rates are bounded, so $\ahatv$ is
bounded and the field points outward on every sphere of sufficiently large
radius. The indices of the zeros inside such a sphere then sum to
one~\cite[Lemma~3, p.~36]{milnor1997}. Both
lemmas are stated for a smooth field. The field of the NEF realization is
smooth on each cube $X$ and continuous elsewhere. If the fixed points found
were all the fixed points of an instance, a smoothing of the field outside
the cubes, small enough to create no zero and to keep the field pointing
outward on the sphere, would give a smooth field with the same zeros and
the same indices, and the sum would be one.

The sum over the fixed points found is one in 2 of the 60 censuses. It
ranges from $-19$ to $17$ at $\Ic = 0$, from $-10$ to $49$ at $-0.015$, and
from $-12$ to $17$ at $-0.025$. If every fixed point not found has index
$+1$ or $-1$, at least 108, 320, and 131 fixed points are not found at the
three values, against the 844, \num{2544}, and \num{1549} found. Their
location and their stability are not known. In the runs of
Section~\ref{subsec:occupancy}, the states assigned to the basin of no fixed
point of the census make up at most \SI{1.31}{\percent} of a run, so the
basins of the fixed points not found hold at most that share of the time.
For the reference model the indices of the 3, 5, and 9 fixed points of
Section~\ref{sec:fixed} sum to one at each value of $\Ic$.

\begin{table}[t]
\caption{Counterparts in the NEF Realization of the Fixed Points of
Table~\ref{tab:fixed}, Over the 20 Instances}
\label{tab:fixed_nef}
\centering
\footnotesize
\setlength{\tabcolsep}{3pt}
\renewcommand{\arraystretch}{1.2}
\begin{tabular}{|S[table-format=-1.3, mode=math]|l|l|c|c|c|c|}
\hline
{\multirow{2}{*}{$\Ic$}} & \multirow{2}{*}{\textbf{Behavior}} &
\multirow{2}{*}{\textbf{Stability}} &
\multicolumn{3}{c|}{\textbf{Distance}} & \textbf{Same} \\
\cline{4-6}
 & & & \textbf{Min.} & \textbf{Med.} & \textbf{Max.} & \textbf{stability} \\
\hline
0        & walk           & stable & $0.15$ & $0.55$ & $1.17$ & 20 \\
         & stop           & stable & $0.16$ & $0.38$ & $0.90$ & 20 \\
         & rest           & saddle & $0.65$ & $1.36$ & $2.17$ & 20 \\
\hline
-0.015   & walk           & stable & $0.38$ & $1.01$ & $3.23$ & 18 \\
         & stop           & stable & $0.24$ & $0.97$ & $1.77$ & 16 \\
         & turn           & saddle & $0.43$ & $1.18$ & $2.79$ & 10 \\
         & rest           & saddle & $0.80$ & $1.51$ & $2.12$ & 17 \\
\hline
-0.025   & walk-and-turn  & stable & $0.10$ & $0.64$ & $2.73$ & 18 \\
         & stop-with-bias & stable & $0.21$ & $0.88$ & $2.54$ & 18 \\
         & walk           & saddle & $0.47$ & $1.33$ & $2.24$ & 16 \\
         & stop           & saddle & $0.44$ & $1.29$ & $1.98$ & 13 \\
         & turn           & saddle & $0.11$ & $1.09$ & $7.03$ & 7 \\
         & rest           & saddle & $0.73$ & $1.38$ & $1.89$ & 19 \\
\hline
\multicolumn{7}{|l|}{\textbf{Fixed points found per instance, lower median
[smallest, largest]}} \\
\hline
{$\Ic$} & \multicolumn{1}{c|}{\textbf{All}} &
\multicolumn{2}{c|}{$d_{\mathrm{ref}} > 0.5$} &
\multicolumn{3}{c|}{\textbf{Stable,} $d_{\mathrm{ref}} > 0.5$} \\
\hline
0        & \multicolumn{1}{c|}{32 [8, 87]} &
\multicolumn{2}{c|}{31 [7, 86]} &
\multicolumn{3}{c|}{5 [0, 38]} \\
\hline
-0.015   & \multicolumn{1}{c|}{121 [72, 208]} &
\multicolumn{2}{c|}{120 [72, 208]} &
\multicolumn{3}{c|}{53 [25, 114]} \\
\hline
-0.025   & \multicolumn{1}{c|}{76 [42, 127]}  &
\multicolumn{2}{c|}{71 [40, 121]} &
\multicolumn{3}{c|}{27 [9, 44]} \\
\hline
\end{tabular}
\end{table}

\begin{figure}[t]
\centering
\includegraphics[width=\columnwidth]{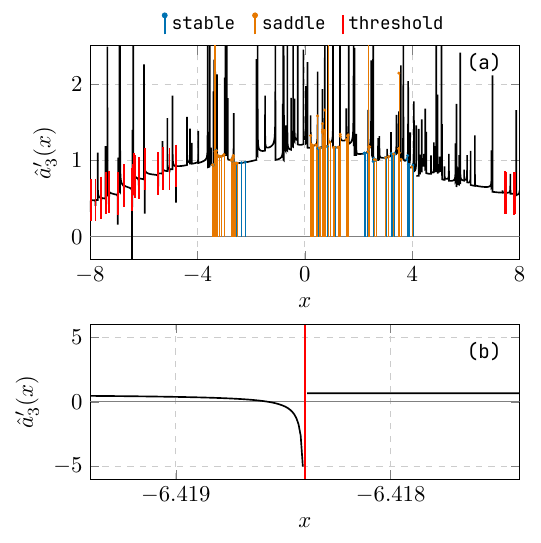}
\caption{Slope $\hat{a}_3'(x)$ of the decoded function of unit 3 of instance 3
at $\Ic = -0.015$: (a) over the envelope $|x| \le 8$, with the fixed points of
the unit and the thresholds of the tuning curves of the neurons whose
decoder and encoder have
opposite signs; (b) a zoom at the threshold $x = -6.418$.}
\label{fig:slope}
\end{figure}

The stability test of Section~\ref{sec:fixed} applies to each fixed point,
and the condition $\hat{\Dm}(\rv^\ast) \succ 0$ holds, because the slope of
each decoded function is positive at every fixed point found for the NEF
realization.
Where a decoded function has negative slope, $\hat{\Dm} \not\succ 0$ and
the test does not apply. The condition is a property of the decoders, and
it is found numerically, on a grid of step $10^{-4}$ over the radius of
each ensemble, to fail only on intervals of width smaller than
$2 \times 10^{-3}$ beside the thresholds of the tuning curves of some
neurons of each ensemble,
all beyond the region of the attractors of the reference model, as
Fig.~\ref{fig:slope} shows for one ensemble. The
slope of a decoded function is negative on an interval on the firing side
of the threshold of the tuning curve of every neuron whose decoder and
encoder have opposite signs, since the slope of the LIF tuning curve is
unbounded at its threshold and the term of that neuron dominates the sum
on that interval. Between 2 and 50 of the 200 neurons of an ensemble, over
the 200 distinct ensembles of the 20 instances,
have a decoder and an encoder of opposite signs. Among these neurons, the
smallest magnitude of the threshold of a tuning curve is $4.80$,
beyond the bound $|x_i^\ast| \le 4.7$ on the components of the attractors
of the reference model stated in Section~\ref{sec:models}. In the ensemble of
Fig.~\ref{fig:slope} the intervals of negative slope have a width smaller than
$2 \times 10^{-4}$, and the slope is positive at all 150 fixed points found in
its instance, each drawn as a stem from the axis to the slope at that point.
The condition holds as well at a fixed point not found by the census, unless
one of its components lies in an interval of negative slope.

The census finds between 8 and 208 fixed points per instance of the NEF
realization, against the 3, 5, and 9 of the reference model. Most of them have
$d_{\mathrm{ref}} > 0.5$, and up to 114 of these are stable. The
counterparts of the attractors are displaced by at most $3.23$. At the
baseline value their median left-right asymmetry across the 20
instances is $0.5$ at walk and $0.7$ at stop, against $0.3$ and $0.1$ at
$\Ic = 0$. In three instances at the offset-search value, both
attractors of a side have their counterparts near the turn saddle, where
these instances have stable fixed points and the reference model a
saddle. Since the fixed points of the NEF realization depend on the decoders
through $\ahatv$ alone, every one of these departures is due to the
static distortion.

\subsection{Basin Occupancy and Dwell Times}
\label{subsec:occupancy}

The basin occupancy of an attractor is the share of the time that the state
spends in the basin $B \in \mathcal{B}(\Rset^5)$ of the attractor over a
run. Over a run of $n$ time steps, each of constant duration $h$, the state
spends the time $h \sum_{k=1}^{n} \mathds{1}_B(\xv_k)$ in $B$, so the
basin occupancy is
\begin{equation*}
  \frac{h \sum_{k=1}^{n} \mathds{1}_B(\xv_k)}{n h}
  = \frac{1}{n} \sum_{k=1}^{n} \mathds{1}_B(\xv_k).
\end{equation*}
At each value of $\Ic$, the
basin occupancies are measured on the 20 runs of the reference model of
Section~\ref{subsec:dwell} and on 20 runs of the NEF realization of the same
duration, one per instance. Each run of the NEF realization is driven by the
same process noise sequence as a run of the reference model, so the two are
compared under the same noise. The state of
the NEF realization that corresponds to $\xv_{k+1}$ is $\xv(t)$ at the last
\SI{1}{\milli\second} time step of the hold of $\wv_k$, at
$t = (k+1)h - \SI{1}{\milli\second}$, since $\xv_{k+1}$ depends on $\wv_k$
while $\wv(t) = \wv_{k+1}$ for $t \ge (k+1)h$.

A state is assigned to the basin of the fixed point to which it converges under
iteration of the map
$\xv \mapsto \Wm\,\av(\xv)$ for the reference model and
$\xv \mapsto \Wm\,\ahatv(\xv)$ for the NEF realization. For the NEF
realization this map is the Euler step of length $\tau$ of the deterministic
system of Section~\ref{subsec:nef_fixed}, so the two have the same fixed
points, and the basins of the map are
adopted as the basins of the NEF realization. The map is iterated from the
state until two successive iterates lie within a distance of $10^{-8}$ of one
another, for at most \num{20000} iterations. The state is assigned to the basin
of a fixed point of the census if the iteration stops within that limit and the
last iterate lies within a distance of $10^{-3}$ of the fixed point. Otherwise
the state remains unassigned and is not counted toward any share. At least
\SI{98.6}{\percent} of the states of each run of the NEF realization are
assigned to a basin. The standard error of a share is estimated by the method
of batch means, with 20 batches of \SI{100}{\second}. At \SI{2000}{\second}
it is below \SI{5}{\percent} of the share in every run of the reference
model, the criterion at which a run is stopped, and, in the NEF realization,
below \SI{10}{\percent} of each share of at least \SI{1}{\percent}.

The state of the reference model spends the entire duration of each run in
the basins of the attractors. The stable fixed points of the NEF realization
are therefore classified by $d_{\mathrm{att}}$, their distance from the nearest
attractor of the reference model. A stable fixed point is counted near an
attractor when $d_{\mathrm{att}} < 1.1$, the radius of the balls of
Section~\ref{subsec:dwell}. A fixed point unique to the NEF realization is
defined as a stable fixed point with $d_{\mathrm{att}} \ge 1.1$.

Each stable fixed point of the NEF realization occupied at $\Ic = -0.015$
with a share of at least \SI{1}{\percent} is continued toward $\Ic = 0$,
i.e., recomputed as the value of $\Ic$ is raised in steps of $0.00025$ with
the tuning curves of the instance unchanged. At each step the fixed point is
found by Newton iteration on $\xv = \Wm\,\ahatv(\xv)$, with $\Wm$ evaluated
at the new value of $\Ic$ and the iteration started at the fixed point of
the previous step. The fixed point is considered to exist at a step when the
iteration converges within a distance of $0.5$ of the fixed point of the
previous step,
and to be stable when the largest eigenvalue of $\hat{\Jm}$ at the fixed
point is below one. The largest $\Ic$ at which the fixed point exists and is
stable is recorded. By the same continuation, the value of $\Ic$ at which
the saddle-node bifurcation of the reference model occurs is recovered
within two steps.

The dwell times of the NEF realization are measured on a repetition of each
of its runs. The definition of a dwell given in Section~\ref{subsec:dwell}
is adopted, with each stable fixed point of the NEF realization in place of
an attractor of the reference model. The time spent in each basin differs
between a run and its repetition by at most \SI{2.3}{\second} of the
\SI{2000}{\second} of the run.

Table~\ref{tab:occupancy} lists the share of the time that the state of the
NEF realization spends in the basins of the stable fixed points with
$d_{\mathrm{att}}$ below $1.1$, $1.6$, and $2.5$. At $\Ic = 0$ the reference
model divides its time equally between walk and stop, by the symmetries of
Section~\ref{sec:fixed} and the uniqueness of $\pi$, and the share of the NEF
realization at $d_{\mathrm{att}} < 1.1$ is at least \SI{94}{\percent} in 19 of
the 20 instances. In the remaining instance \SI{53}{\percent} of the time is
spent at stable fixed points with $1.1 < d_{\mathrm{att}} < 1.3$.
At $\Ic = -0.015$ the reference model again divides its time equally between
walk and stop, while the share of the NEF realization at
$d_{\mathrm{att}} < 2.5$ is at most
\SI{66}{\percent} in every instance. At least \SI{96}{\percent} of the
remaining time is spent at asymmetric fixed points, defined as fixed points at
which $x_1 + x_2$ and $x_4 + x_5$ differ by more than $0.5$. In each instance at
least one
occupied asymmetric fixed point remains stable above $\Ic = -0.015$. Across
the 20 instances, the median of the largest $\Ic$ at which an occupied
asymmetric fixed point is stable is $-0.0120$, and the values range from
$-0.0135$ to $-0.0010$. Only the stable fixed points occupied with a share of
at least \SI{1}{\percent} are continued, so the largest $\Ic$ found by the
continuation is a lower bound on the largest $\Ic$ at which the instance
has a stable asymmetric fixed point.
At $\Ic = -0.025$ the reference model divides its time equally among its four
asymmetric attractors. Across the 20 instances, the median share of the NEF
realization at $d_{\mathrm{att}} < 1.1$ is \SI{49}{\percent}, and the median
share at $d_{\mathrm{att}} < 1.6$ is \SI{82}{\percent}. In the three instances
in which every stable fixed point has $d_{\mathrm{att}} > 1.59$, the share at
$d_{\mathrm{att}} < 2.5$ is at least \SI{95}{\percent}.
Table~\ref{tab:dwell_nef} lists the dwells of the NEF realization in the
form of Table~\ref{tab:dwell}. The dwells of the NEF realization fail the
geometric test at the three values of $\Ic$, while those of the reference
model fail it only at $\Ic = 0$. At each value of $\Ic$ the distance of the
dwells of the NEF realization is above its critical value, the distance
exceeded by \SI{5}{\percent} of geometric samples of the same size. Their shape
is below its \SI{95}{\percent} interval, i.e., an excess of short dwells. The
mean dwell of the NEF realization is \SI{46}{\second},
\SI{10}{\second}, and \SI{16}{\second} at $\Ic = 0$, $-0.015$, and $-0.025$,
against \SI{41}{\second}, \SI{77}{\second}, and \SI{22}{\second} for the
reference model.
The excess of short dwells is due to passages between neighboring stable
fixed points. At the baseline value two stable fixed points of an instance
lie at a distance as small as $0.005$ from one another. When the core sets of
stable fixed points at a distance below $2.2$ from one another, twice the
radius of the balls, are merged,
between 5 and 12 core
sets remain per instance at the baseline value. The shape of the merged
dwells lies inside its \SI{95}{\percent} interval at the three values of $\Ic$,
and their mean
at the baseline value is \SI{13}{\second}. They still fail the geometric
test, by the distance alone.

The counterpart of an attractor is the stable fixed point of the instance
nearest to it, and the state also dwells at other stable fixed points near
the attractor. At $\Ic = 0$, 15 of the 20 instances have two or more stable
fixed points within a distance of $1.6$ of walk or of stop. Across the 20
instances, the
median share of the time spent at the counterparts of walk and stop is
\SI{54}{\percent}, the share ranges from \SI{6}{\percent} to
\SI{100}{\percent}, and the median share of the time spent at the other
stable fixed points with $d_{\mathrm{att}} < 1.6$ is
\SI{46}{\percent}.

Under the published process noise the NEF realization dwells at its own
stable fixed points. Without contralateral inhibition, $\Ic = 0$, it dwells
where the reference model dwells, near walk and stop, with at least
\SI{94}{\percent} of the time spent at stable fixed points with
$d_{\mathrm{att}} < 1.6$ in every instance.
At the baseline value, $\Ic = -0.015$, the census of
Section~\ref{subsec:nef_fixed} alone cannot answer where the state dwells,
and the basin occupancies under the published process noise provide the
answer. The NEF realization dwells mostly where the reference model is without
attractor, at asymmetric fixed points unique to it. Across the 20 instances, the
median share of the time is
\SI{79}{\percent} at these fixed points and \SI{81}{\percent} at all fixed
points unique to it. At this value of the contralateral
inhibition only the walk and stop attractors exist for the reference model,
and its asymmetric attractors exist for $\Ic < -0.0156$, beyond the
saddle-node bifurcation. Under the static distortion, the NEF realization
has stable asymmetric fixed points up to at least $\Ic = -0.0135$ in every
instance and up to at least $-0.0120$ in 14 of the 20.
At the offset-search value, $\Ic = -0.025$, the NEF realization again dwells
mostly where the reference model dwells, near its four asymmetric attractors.
Across the 20 instances, the median share of the time spent at stable fixed
points with $d_{\mathrm{att}} < 1.6$ is \SI{82}{\percent}, and the share is
above \SI{50}{\percent} in 16 of the 20.
At the baseline and the offset-search values of $\Ic$ the dwells of the
reference model pass the geometric test. At these two values the mean dwell
of the NEF realization is \SI{10}{\second} and \SI{16}{\second},
respectively, against \SI{77}{\second} and \SI{22}{\second} for the
reference model. At the three published values of $\Ic$ the dwells of the
NEF realization fail the geometric test, with an excess of short dwells.

\begin{table}[t]
\caption{Share of the Time the NEF Realization Spends Near the Attractors
of the Reference Model, in Percent, Median [Smallest, Largest] Over the 20
Instances}
\label{tab:occupancy}
\centering
\footnotesize
\setlength{\tabcolsep}{4pt}
\renewcommand{\arraystretch}{1.2}
\begin{tabular}{|S[table-format=-1.3, mode=math]|c|c|c|}
\hline
{\multirow{2}{*}{$\Ic$}} &
\multicolumn{3}{c|}{\textbf{Distance from an attractor}} \\
\cline{2-4}
 & \textbf{Below 1.1} & \textbf{Below 1.6} & \textbf{Below 2.5} \\
\hline
0        & $100$ [$47$, $100$] & $100$ [$95$, $100$] & $100$ [$95$, $100$] \\
\hline
-0.015   & $19$ [$0$, $61$] & $34$ [$4$, $63$] & $53$ [$33$, $66$] \\
\hline
-0.025   & $49$ [$0$, $98$] & $82$ [$0$, $98$] & $89$ [$51$, $98$] \\
\hline
\end{tabular}
\end{table}

\begin{table}[t]
\caption{Dwells of the NEF Realization Within Radius $1.1$ of Its Stable
Fixed Points, Pooled Over the 20 Runs at Each Value of $\Ic$}
\label{tab:dwell_nef}
\centering
\footnotesize
\setlength{\tabcolsep}{4pt}
\renewcommand{\arraystretch}{1.2}
\begin{tabular}{|S[table-format=-1.3, mode=math]|r|r|c|c|}
\hline
{$\Ic$} & \textbf{Dwells} & \textbf{Mean (\si{\second})} &
\begin{tabular}[c]{@{}c@{}}\textbf{Gamma shape}\\\textbf{[interval]}\end{tabular} &
\begin{tabular}[c]{@{}c@{}}\textbf{Kolmogorov}\\\textbf{distance (critical)}\end{tabular} \\
\hline
0        &  825 & 45.6 & 0.91 [0.94, 1.10] & 0.048 (0.037) \\
\hline
-0.015   & 3852 & 10.2 & 0.92 [0.97, 1.05] & 0.030 (0.017) \\
\hline
-0.025   & 2351 & 16.4 & 0.86 [0.96, 1.06] & 0.045 (0.022) \\
\hline
\end{tabular}
\end{table}

\subsection{Decay of the Coupling Distance}
\label{subsec:nef_coupling}

\begin{figure}[t]
\centering
\includegraphics[width=\columnwidth]{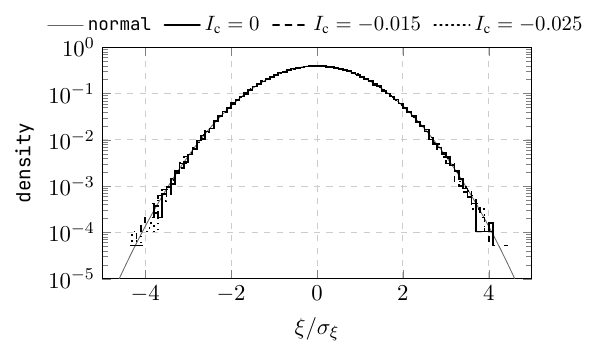}
\caption{Density of the filtered spike noise $\xi_i$ of the NEF realization,
scaled by its standard deviation $\sigma_\xi$ and taken at the end of each
hold of $\wv_k$, against the standard normal density. The samples are pooled
over the two tabulated attractors of Table~\ref{tab:fixed}, the 20 instances
and the five units at each published value of $\Ic$.}
\label{fig:spike_noise}
\end{figure}

The spike noise differs between two copies of the NEF realization and sets
the floor of their coupling distance, so it is measured first. At the
average firing rates of the 200 neurons stated in Section~\ref{sec:models}, a
window of one synapse time constant, $\tau = \SI{20}{\milli\second}$, contains
between 279 and 444 spikes of one ensemble. Over the 20 instances, the mean of
these rates at each attractor and unit lies between \SI{86}{\per\second} and
\SI{96}{\per\second}. Each value of the filtered spike noise is therefore an
average over several hundred spikes, which makes a distribution close to
Gaussian plausible but does not establish it. The test of the next paragraph
and the density shown in Fig.~\ref{fig:spike_noise} illustrate how close the
distribution is to a Gaussian distribution.
The filtered spike noise is measured at the attractors of
Table~\ref{tab:fixed}. Each ensemble of the 20 instances built at each value
of $\Ic$ is simulated twice under the held-sample noise, once in spiking and once in
rate neurons with the same tuning curves and decoders, so that the two
simulations share the static distortion. The spike noise $\xi_i$ of ensemble $i$ is the
difference between the decoded outputs of the two simulations, from which the static
distortion cancels. The difference is sampled at the end of each hold of
$\wv_k$, once per time step, and its standard deviation is $\sigma_\xi \in
[0.056, 0.081]$.
The form of the distribution of $\xi_i$ is tested against a Gaussian
distribution in each set of samples and in aggregate. Each pair of
simulations yields a set of 950 samples, and the 600 sets cover the 20
instances, the five ensembles,
and the two tabulated attractors of Table~\ref{tab:fixed} at each of the
three values of $\Ic$. In each set the skewness $\gamma_1$ and the excess
kurtosis $\gamma_2$ of the samples, both zero for a Gaussian distribution,
are computed. Over the 600 sets, $\gamma_1 \in [-0.25, 0.26]$ and
$\gamma_2 \in [-0.44, 0.59]$. For 600 sets of 950 samples of a Gaussian
distribution, the largest $|\gamma_1|$ exceeds $0.26$ and the largest
$\gamma_2$ exceeds $0.59$ in about half of the cases. In every set the
Kolmogorov distance between the distribution of the samples and the
Gaussian distribution of the same mean and standard deviation is at most
$0.039$. For 600 sets of 950 samples of a Gaussian distribution, the
largest Kolmogorov distance exceeds $0.039$ in about \SI{64}{\percent} of
the cases.
Pooled over
the attractors, the instances, and the ensembles at each value of $\Ic$,
\num{190000} samples, the distribution is Gaussian to within a Kolmogorov
distance of $0.002$, as Fig.~\ref{fig:spike_noise} shows. The spike noise is
therefore close to Gaussian in every ensemble and Gaussian in aggregate to the
resolution of the test.

The synchronous coupling of Section~\ref{subsec:rate} is run on the NEF
realization with 10 pairs of copies in each of the 20 instances, 200 pairs
in all, and on 200 pairs of copies of the reference model, each pair under
the process noise sequences of one pair of the NEF realization. The decay
rates of the NEF realization and of the reference model are therefore
calculated under the same process noise. The state of the NEF realization is
taken at the instant defined in Section~\ref{subsec:occupancy}, and both
copies of a pair are started from $\rv_0 = \mathbf{0}$. After the switch
the two copies of the NEF realization are driven by the same held-sample
noise sequence, and each copy generates its own spike noise, so their
distance decays to a floor $f$ above zero. The floor and the decay rate
are computed as in Section~\ref{subsec:rate}. The \SI{95}{\percent}
interval of the ratio of the two decay rates is a bootstrap interval over
the 20 instances: the instances are resampled with replacement, each with
its 10 pairs and the 10 pairs of the reference model driven by the same
process noise, and the ratio of the two pooled rates is recomputed on each
resample. The interval covers the variation of the ratio with the tuning
curves and with the process noise sequences of an instance.

Over the 200 pairs $f$ is $0.15$ at each value of $\Ic$, against at most
$0.023$ for the reference model. Across the 20 instances, the floor of the
NEF realization ranges from $0.13$ to $0.23$. The decay rate of the NEF
realization over the 200 pairs is \SI{0.99}{\per\second} against the
reference model's \SI{0.78}{\per\second} at $\Ic = 0$,
\SI{1.79}{\per\second} against \SI{1.31}{\per\second} at $-0.015$, and
\SI{1.36}{\per\second} against \SI{1.05}{\per\second} at $-0.025$, between
\SI{27}{\percent} and \SI{37}{\percent} above the rate of the reference
model, as Fig.~\ref{fig:coupling} shows. The rates of the reference model
differ from the rates of Section~\ref{subsec:rate}, which are calculated
over \num{2000} pairs. The intervals of the ratio are $[1.04, 1.68]$ at
$\Ic = 0$, $[1.14, 1.63]$ at $-0.015$, and $[1.13, 1.52]$ at $-0.025$, all
above one. Across the 20 instances, each with 10 pairs, the median ratio is
$1.23$, $1.03$, and $1.39$ at the three published values of $\Ic$, and the
decay rate of the NEF realization is the higher of the two in 17, 12, and
16 instances. At the baseline value the difference is therefore resolved by
the pooled rate and not by the 10 pairs of a single instance.

After the switch the two copies of a pair have the same process noise and
the same static distortion and differ only in their spike noise, which
holds them a distance $f$ apart. As in Section~\ref{subsec:rate}, $d_n$ is
an upper bound on the average Wasserstein distance between the $n$-step
laws of the NEF realization started at the states of the two copies at the
switch. The bound decreases to $f$ and not to zero, so the measurement does
not establish the convergence of the two laws to one another. The
ergodicity of the NEF realization remains to be proved.

Under the same process noise the coupling distance $d_n$ of the NEF
realization decays faster than that of the reference model, by
\SI{27}{\percent} to \SI{37}{\percent} in the pooled decay rate at the
three published values of $\Ic$. The coupling distance of the NEF
realization decays to a floor of $0.15$ set by the spike noise and not to
zero.

\subsection{Summary of the Comparison}

The question of Section~\ref{sec:models}, what becomes of the fixed points
and of the noise-driven behavior when the network is implemented in spiking
neurons, is answered by three measured differences between the NEF
realization and the reference model:
\begin{enumerate*}[label=\arabic*)]

  \item between 8 and 208 fixed points found per instance against the 3, 5,
  and 9 of the reference model, with the counterparts of the attractors
  displaced by at most $3.23$ and, at the offset-search value, every stable
  fixed point of three instances with $d_{\mathrm{att}} > 1.59$;

  \item at the baseline value, a median share of \SI{79}{\percent} of the
  time, across the 20 instances, spent at asymmetric fixed points unique to
  the NEF realization, whereas the asymmetric attractors of the reference
  model exist only for $\Ic < -0.0156$; and

  \item a coupling distance that decays \SI{27}{\percent} to
  \SI{37}{\percent} faster than that of the reference model, to a floor of
  $0.15$ set by the spike noise.

\end{enumerate*}
The fixed points of the NEF realization are the solutions of
$\rv^\ast = \Wm\,\ahatv(\rv^\ast)$, an equation in which neither the spike
noise nor the discretization of the first-order lag appears. The static
distortion alone therefore sets the number and the location of the fixed
points and the values of $\Ic$ at which stable asymmetric fixed points
exist. The floor of the coupling distance is set by the spike noise. In the
occupancies, the dwell times, and the rate measured in this section, the
contributions of the discretization of the first-order lag, the static
distortion, and the spike noise are not separated.

 \section{Discussion} \label{sec:discussion}
The analysis of the reference model in Sections~\ref{sec:fixed}
and~\ref{sec:ergodic} and of its NEF realization in
Section~\ref{sec:realization} provides the results needed to address two topics
of interest to the authors, namely, Guaranteed Safe Artificial Intelligence
(GSAI) and Whole-Brain Emulation (WBE).

\subsubsection{Guaranteed Safe Artificial Intelligence}
The GSAI framework of Dalrymple et al.~\cite{dalrymple2024} builds on three
components, a world model, a safety specification, and a
verifier~\cite[Fig.~1, p.~6]{dalrymple2024}, each placed on its own scale of
levels. In this paper
the system is the DN network, specified by the reference model and implemented
by the NEF realization.
\begin{itemize}[nosep,leftmargin=*]
\item \emph{World model.} The world model describes the environment of the
system. Its scale extends from Level~0 to
Level~5~\cite[Sec.~3.2, p.~6]{dalrymple2024}. In this paper the world model
describes the odor field, which enters the network as the stop suppression and
the steering input, and the kinematics of the fly, which the locomotor map
advances from the outputs of the network. The world model of this paper is the
simplest one, the no-odor condition, $\uv = \mathbf{0}$, and
Theorem~\ref{thm:ergodic} is applicable because it holds for every constant
input.
\item \emph{Safety specification.} The safety specification states the desired
safety properties in terms of the world model. Its scale extends from Level~0
to Level~7~\cite[Sec.~3.3, p.~9]{dalrymple2024}. A safety specification of the
locomotor behavior under that world model is a statement about where the state
of the network dwells and how fast the effect of its initial state decays, the
quantities measured in Sections~\ref{sec:ergodic} and~\ref{sec:realization}.
\item \emph{Verifier.} The verifier provides a quantitative guarantee of the
extent to which the system satisfies the specification. Its scale extends from
Level~0 to Level~10 in the order of the strength of the guarantee, and a
strong guarantee needs a verifier at Level~8, 9,
or~10~\cite[Sec.~3.4, pp.~11 and~12]{dalrymple2024}. The verifier of the
decoded dynamics provides guarantees at two levels. The existence, local
uniqueness, and stability of each fixed point in the census of the NEF
realization are proved by interval arithmetic, the formal proof case of
Level~9, while the completeness of the census rests on a search whose coverage
is only asymptotic, Level~6~\cite[Sec.~3.4, p.~12]{dalrymple2024}. The
completeness test of Section~\ref{subsec:nef_fixed} shows that 58 of the 60
censuses are incomplete.
\end{itemize}

The reference model and the NEF realization differ in the quantities of the
safety specification (Section~\ref{sec:realization}).
The effect of the initial state, measured by the coupling distance, decays
\SI{27}{\percent} to \SI{37}{\percent} faster for the NEF realization than for
the reference model.
At the baseline value, $\Ic = -0.015$, the NEF realization spends a median
\SI{81}{\percent} of its time at fixed points unique to it, defined in
Section~\ref{sec:realization}.
The results presented here
suggest that the model to be verified is the NEF realization, since a guarantee
established on it covers these fixed points.  For the verifier, the NEF
realization is described by the decoded dynamics~\eqref{eq:nengo}, in which the
spike noise enters as a disturbance and sets the floor to which the coupling
distance decays. A bound on the spike noise, whose measured distribution is
close to Gaussian (Section~\ref{subsec:nef_coupling}), remains to be derived
from the LIF equations.

\subsubsection{Whole-Brain Emulation}
Sandberg~\cite[Sec.~1, p.~251]{sandberg2013} defines WBE as the possible
future one-to-one modeling of the function of an entire brain. The structure
of a brain is scanned in detail, and a software model is built from the scan
that behaves in essentially the same way as the original, a copy made without
necessarily understanding it. Two of the issues that Sandberg raises for its
feasibility are addressed here on a small network. The reference model and the
NEF realization are two descriptions of one network at two scales, the units
and the spiking neurons. Their connection weights are the same, and the
decoders of the NEF realization are fitted to the activation function of the
reference model.
\begin{itemize}[nosep,leftmargin=*]
\item \emph{Scale separation.} Scale separation is the averaging out of the
states and interactions at scales finer than that of the model, and with it
the finite tolerance of the qualitative dynamics to errors of the
model~\cite[Sec.~3.4, pp.~259 and~260]{sandberg2013}. The comparison presented
here measures the scale separation of this network. The standard deviation of
the spike noise falls as the inverse square root of the number of neurons of
an ensemble (Section~\ref{sec:models}). At 200 neurons per ensemble the spike
noise sets a floor of $0.15$ on the coupling distance. The error due to static
distortion also decreases with the number of neurons, as its inverse square in
the simulations of Eliasmith and Anderson~\cite[Sec.~2.3.3,
p.~48]{eliasmith2003}. At 200 neurons per ensemble the static distortion,
which is fixed in each instance, determines the fixed points of that instance.
Two instances of the NEF realization, with the same connection weights and
built from two random draws of the tuning curves of their neurons, have
different sets of fixed points.
\item \emph{Validation.} Structural validity, the agreement of the model with
the way in which the original operates, is necessary for an emulation and is
not directly observable, so new methods of testing are likely to be
necessary~\cite[Sec.~1.1, p.~253, and Sec.~5, p.~263]{sandberg2013}. The
analysis of this paper compares the two descriptions by their fixed points,
their basin occupancies, and their rates of convergence under the same process
noise. These are properties of the dynamics, and Sandberg places
the validity of an emulation in the dynamics instead of the exact
state~\cite[Sec.~2.3, p.~256]{sandberg2013}.
At the baseline value, $\Ic = -0.015$, the reference model has only the walk
and stop attractors. At the same value, across the 20 instances, the median
share of the time that the NEF realization spends at asymmetric fixed points
unique to it is \SI{79}{\percent}. The baseline value lies within
\SI{4}{\percent} of the value of $\Ic$ below which the reference model has
asymmetric attractors, $-0.0156$, and under the static distortion every
instance of the NEF realization has stable asymmetric fixed points up to at
least $\Ic = -0.0135$. The five-unit network is therefore a counterexample to
the sufficiency of structural agreement. A comparison of the attractors, their
basins, and their stability is consequently a necessary step in verifying an
emulation, even where the original is copied without being understood.
\end{itemize}

In the fruit fly, Berg et al. note a cell type, LHPV6q1, with documented sex
differences in its spontaneous firing rate and no wiring differences in the
connectome~\cite[p.~5519]{berg2026}, and they state that functional analysis
is required to confirm predictions about differences in information
flow~\cite[p.~5520]{berg2026}. The census of the fixed points, the basin
occupancies, and the coupling measurement of this paper are methods for such
an analysis of a connectome model. Their application to larger networks, from
the DN population of the fruit fly to a whole brain, and the certification of
the attractors of these networks are subjects for further research.

\subsubsection{Summary} Three properties of the dynamics are common to GSAI and
to WBE: the fixed points of the network with their stability, the occupancy of
the basins of its attractors under the published process noise, and the rate of
convergence. For GSAI, they are the terms of the safety specification of the
network. For WBE, the comparison presented in this paper is made on the same
three. The reference model and the NEF realization differ in
each of them. The census finds between 8 and 208 fixed points per instance of
the NEF realization, against the 3, 5, and 9 of the reference model. At the
baseline value, $\Ic = -0.015$, the NEF realization spends a median
\SI{81}{\percent} of its time at fixed points unique to it. The coupling
distance decays \SI{27}{\percent} to \SI{37}{\percent} faster for the NEF
realization than for the reference model.  The analysis of this paper determines
all three for the reference model and for the NEF realization. It
proves the existence, local uniqueness, and stability of each fixed point in the
census of the NEF realization, and it measures the scale separation of the
five-unit network.
 \section{Conclusion} \label{sec:conclusion}
The fixed-point analysis of Gattuso et al. assumes noise that is infinitesimal
and uncorrelated, and they state that the saturating nonlinearity and the
correlation structure of the noise need to be taken into account where the
excursions due to the noise are significant~\cite[SI Appendix,
p.~19]{gattuso2025}. This paper presents that extension for the saturating
nonlinearity and for the unit-variance noise of their simulations. The
noise-free reference model is found numerically to have two attractors at the
baseline value of $\Ic$ and four at the offset-search value, and the
noise-driven reference model is proved to have a unique stationary distribution.
The excursions due to this noise are significant. The state passes from the
neighborhood of one attractor to that of another, on average every
\SI{77}{\second} at the baseline value and every \SI{22}{\second} at the
offset-search value. These dwells pass the geometric test and therefore exhibit
the signature of noise-driven switching in a multistable
system~\cite[p.~14]{hancock2025}.

The mean dwells and the geometric test are reported for balls of radius $1.1$
about the attractors. At a radius of $2.5$ the dwells are shorter and fail the
geometric test (Section~\ref{subsec:dwell}). The signature of noise-driven
switching is therefore found with the smaller balls and not with the larger
ones. The switching rates between individual attractors are not measured.
The completeness test, that the indices of the fixed points of a census
sum to one~\cite[Lemma~3, p.~36]{milnor1997}, is failed by 58 of the 60 censuses
of the NEF realization (Section~\ref{subsec:nef_fixed}). The contributions of
the discretization of the first-order lag, the static distortion, and the spike
noise to the occupancy and to the rate are not separated. Gattuso et al.  add
two odor-gated terms to the input, a stop suppression and a steering
input~\cite[p.~10]{gattuso2025}, to simulate the presence of an attractive odor
and then its absence. With the stop suppression alone, which is constant while
the odor is present, the input is piecewise constant, and the constant input
assumed throughout the analysis presented here applies on each interval. The
steering input depends on the heading of the fly, which the locomotor map
computes from the outputs of the network, and it is set to zero in the analysis
(Section~\ref{sec:ergodic}). The effect of this feedback on the dynamics of the
network has not been investigated. The e-folding time of the coupling distance,
between \SI{0.69}{\second} and \SI{1.2}{\second} at the three values of $\Ic$,
gives the time scale of the convergence of the law of the state
(Section~\ref{subsec:rate}). An input that varies slowly in comparison with it
is the case treated by the adiabatic theorems for Markov
chains~\cite[Sec.~3, Theorem~2]{kovchegov2009},
\cite[Sec.~1, Theorem~1]{bradford2010}. These theorems are proved for
chains on a finite state space whose kernel is a mixture of an initial and a
final kernel. They bound the number of steps over which the change has to be
spread for the law of the state at its end to be close to the stationary
distribution of the final kernel. In the first of them the bound is of the
order of the square of the mixing time of the final kernel, the number of
steps in which that kernel alone brings every initial law close to its
stationary distribution. Whether the law of the reference model, a chain on
$\Rset^5$ whose kernel is shifted by the input, stays close to the stationary
distribution of Section~\ref{sec:ergodic} for the current value of the input
has not been investigated. Periodic inputs are a further case.
The contralateral inhibition is also constant throughout the analysis.  However,
in the studies cited in Section~\ref{sec:intro} it is supplied by neurons whose
activity varies in time. A slow deepening of the inhibition by \SI{4}{\percent}
from the baseline value passes the saddle-node bifurcation at $\Ic = -0.0156$
and adds the four asymmetric attractors of Section~\ref{sec:fixed}. Whether the
law of the state then stays close to the stationary distribution for the
current value of the inhibition has not been investigated.
The ipsilateral term is zero in the weight matrix~\eqref{eq:W}, $\Ii = 0$, and
throughout the analysis of this paper. Gattuso et al. replace it by an
excitatory or an inhibitory weight in simulations without contralateral
inhibition~\cite[p.~3]{gattuso2025}. In those simulations the forward and the
angular velocity change in the same direction, whereas under the contralateral
inhibition they change in opposite directions~\cite[p.~6]{gattuso2025}.  The
effect of a nonzero ipsilateral term on the fixed points, on the stationary
distribution, and on the rate of convergence has not been investigated. The
ipsilateral term is considered a second candidate for action selection alongside
the contralateral inhibition.
Each unit of the network stands for a population of DNs with one locomotor
function. In the connectome of one female fly, Bates et al. count more DNs than
effector neurons, \num{1316} against \num{1031}, and find within each cluster of
DNs and ascending neurons many parallel pathways with slightly different inputs
or outputs~\cite[p.~967]{bates2026}. The five units lump these pathways, and the
analysis of this paper does not resolve the differences between them.
The five-unit network also has no ascending input, although \SI{25}{\percent} of
the synaptic input of the central brain comes from the ventral nerve cord
through ascending neurons~\cite[p.~140]{schlegel2024} and most effector neurons
are influenced by both DNs and ascending neurons~\cite[p.~961]{bates2026}. The
effect of this feedback on the attractors of the network has not been
investigated.

The fixed points of the five-unit network of Gattuso et al. are found over a
range of the contralateral inhibition that includes the baseline and the
offset-search values, the network under its published process noise is proved to
be ergodic, and the rate of its convergence is measured by a synchronous
coupling. The same analysis is applied to 20 instances of the NEF realization,
where the static distortion determines the fixed points in each of them. The
census finds between 8 and 208 fixed points per instance, against the 3, 5, and
9 of the reference model, and the existence, local uniqueness, and stability of
each are proved with interval arithmetic. Under the process noise, the NEF
realization dwells near walk and stop at $\Ic = 0$. At the baseline value, at
which the
reference model has only the walk and stop attractors, it spends a median of
\SI{79}{\percent} of the time at asymmetric fixed points unique to it.  Its
pooled coupling distance decays \SI{27}{\percent} to \SI{37}{\percent} faster
than that of the reference model, to a floor set by the spike noise. The NEF
realization is therefore a richer dynamical system than the reference model,
with additional fixed points, time spent at asymmetric fixed points at the
baseline value, and a faster decay of the coupling
distance.
 \appendix[Glossary]
\label{app:glossary}

\begin{list}{}{\setlength{\labelwidth}{0pt}\setlength{\labelsep}{1em}\setlength{\leftmargin}{1em}\setlength{\itemindent}{-\leftmargin}\setlength{\itemsep}{0pt}\setlength{\parsep}{0pt}\setlength{\topsep}{0pt}\setlength{\partopsep}{0pt}\renewcommand{\makelabel}[1]{\hspace{\labelsep}\textbf{#1}}}

\item[antisymmetric subsystem] Part of the linearization of the reference
model at the origin along the direction
$\mathbf{b} = (1, 1, 0, -1, -1)^{\mathrm{T}}$, in which the two units of
one side move opposite to the two units of the other side and the stop
unit stays at zero. Its eigenvalue is $1 - 2.5\,\Ic$, and Gattuso et al.
set the self-excitation at its stability transition
(Sections~\ref{sec:models} and~\ref{sec:fixed}). In their decomposition
of the dynamics of the units it controls the angular velocity, and the
symmetric subsystem the forward velocity (Section~\ref{sec:models}).

\item[attractor] Set of states on which many trajectories of the noise-free
system converge~\cite[Glossary]{hancock2025}. Throughout this paper an
attractor is a stable fixed point, defined in Section~\ref{sec:fixed}.

\item[basin occupancy] Share of the time that the state of a noise-driven
system spends in the basin of an attractor over a run, defined in
Section~\ref{sec:realization}. Meyn and Tweedie call this share the
occupation probability of the basin~\cite[Sec.~18.5, Eq.~(18.30), p.~466]{meyn1993}, although
it is computed from one run; for an ergodic system it approaches the
probability of the basin under the stationary distribution as the run
lengthens.

\item[basin of attraction] Set of the states from which the trajectory of
the noise-free system converges to a given attractor~\cite[Glossary]{hancock2025},
defined for the two systems in Section~\ref{sec:realization}. Under the noise
the state passes from one basin to another, and the share of the time spent in
the basin of an attractor is the basin occupancy of the attractor.

\item[batch means] Method for estimating the standard error of a time
average over one run of a process whose successive values are
correlated~\cite[Sec.~3.1, Eq.~(4)]{flegal2008}. The run is divided into
consecutive batches of equal duration, the average is computed in each
batch, and the standard error of the average over the run is the standard
deviation of the batch averages divided by the square root of the number
of batches. The basin occupancies of Section~\ref{sec:realization} use 20
batches of \SI{100}{\second} and the estimate as a stopping criterion.

\item[bifurcation] Change of the set of fixed points of a system, or of
their stability, as a parameter passes through a particular value, in the
words of Kuznetsov the appearance of a topologically nonequivalent
phase portrait under variation of
parameters~\cite[Definition~2.11, p.~57]{kuznetsov1998}, and in those of
Hancock et al. ``a qualitative change in dynamics produced when a
control parameter reaches a critical point''~\cite[Glossary]{hancock2025}.
The sweep of Section~\ref{sec:fixed} has a saddle-node and two pitchfork
bifurcations.

\item[Borel set] Member of the Borel $\sigma$-algebra, a set of states for
which the probability that the state lies in the set is defined. The
balls, the cubes, and the basins of attraction of this paper are Borel
sets.

\item[census] Numerical search for the fixed points of a noise-free system at
one value of $\Ic$, from random starting states (Sections~\ref{sec:fixed}
and~\ref{subsec:nef_fixed}). A census reports the fixed points found. The
completeness test detects an incomplete census of the NEF realization.

\item[complementary error function] Function
$\operatorname{erfc}(x) = (2/\sqrt{\pi}) \int_x^\infty
e^{-t^2}\,dt$~\cite[Eq.~7.1.2, p.~297]{abramowitz2013}, twice the
probability that a standard normal variable exceeds $x\sqrt{2}$. In the
remark after Theorem~\ref{thm:ergodic} the minorization constant
$\epsilon$ is expressed through it.

\item[completeness test] Check that the indices of the fixed points of a census
sum to one, described under index of a fixed point.

\item[contraction] Property of a map on a region of the state space by
which the distance between two neighboring states, measured in a metric
$M = \Theta^{\mathrm{T}}\Theta$~\cite[Sec.~3.1]{lohmiller1998}, shrinks at
every step by a factor below one. For a discrete-time system the region
is a contraction region if the largest singular value of the generalized
Jacobian is uniformly below one inside that region~\cite[Sec.~5,
Definition~3]{lohmiller1998}. Proposition~\ref{prop:noglobal} shows that
no metric makes the whole state space a contraction region of the
noise-free reference model.

\item[counterpart] In an instance, the fixed point of the NEF realization with
the same stability as a given fixed point of the reference model and at the
smallest Euclidean distance from it (Section~\ref{subsec:nef_fixed}).

\item[critical value] Value of the Kolmogorov distance that \SI{5}{\percent} of
samples of the geometric distribution, of the same size as the set of dwells,
exceed. The dwells fail the geometric test when their distance is above it
(Section~\ref{subsec:dwell}).

\item[Dirac measure] Probability distribution concentrated at one state,
under which every Borel set that contains the state has probability one
and every other Borel set probability zero. In step~4 of the proof of
Theorem~\ref{thm:ergodic} the initial state of the chain is written as a
probability measure, i.e., the Dirac measure at that state.

\item[dwell] Interval of a run from an entry of the state into the ball of
radius $1.1$ about an attractor, within the basin of that attractor, to its
first
entry into the ball of another attractor, counted in steps
(Section~\ref{subsec:dwell}).

\item[e-folding time] Time over which a quantity that decays
exponentially falls to $1/e$ of its value, the reciprocal of the decay
rate. The decay rates of Section~\ref{subsec:rate} are stated per second,
and the e-folding time of the coupling distance is their reciprocal.

\item[ergodicity] Convergence of the law of the state to a unique stationary
distribution from every initial state. A Markov chain with stationary
distribution $\pi$ is uniformly ergodic if the total variation distance
between its $n$-step transition law and $\pi$ is bounded by a finite
multiple of $\mu^n$ for some $\mu < 1$, the same for every initial
state~\cite[Sec.~3.3, p.~35]{roberts2004}. The noise-driven reference
model under a constant input is uniformly ergodic, as shown in
Theorem~\ref{thm:ergodic}.

\item[Euler-Maruyama discretization] Numerical scheme for a stochastic
differential equation that advances the state over one time step by the
drift multiplied by the step and by the diffusion coefficient multiplied
by the increment of the Brownian motion over the
step~\cite[Sec.~4, Eq.~(4.3), p.~532]{higham2001}; without noise it is
Euler's method. Proposition~\ref{prop:euler} identifies the reference
model with the Euler-Maruyama discretization of the Langevin
equation~\eqref{eq:langevin} at the step $h = \tau$.

\item[fixed point] State at which the noise-free system remains unless it
is perturbed~\cite[Glossary]{hancock2025}. For the reference model the fixed
points are the solutions of $\xv^\ast = \Wm\,\av(\xv^\ast)$
(Section~\ref{sec:fixed}), and for the NEF realization those of
$\rv^\ast = \Wm\,\ahatv(\rv^\ast)$ (Section~\ref{sec:realization}).

\item[geometric test] Comparison of the dwells with the geometric distribution
of the same mean (Section~\ref{subsec:dwell}). The geometric distribution is
the counterpart in steps of $h$ of the exponential distribution that Hancock et
al. give for the dwell times of noise-driven
switching~\cite[p.~14]{hancock2025}. The test has two measures, the Kolmogorov
distance of the dwells to the geometric distribution and the shape of a gamma
distribution fitted to the dwells. The shape is one for the geometric
distribution, above one for a deficit of short dwells, and below one for an
excess. The dwells pass the test when the distance is below its critical value
and the shape is inside the central \SI{95}{\percent} interval of its values
under the geometric distribution.

\item[Harris recurrent] Property of a set of states to which the chain
returns infinitely often with probability one from every state of the
set, and of an irreducible Markov chain every set of positive
irreducibility measure of which has this property~\cite[Ch.~9,
p.~204]{meyn1993}. Proposition~\ref{prop:harris} establishes it for the
reference model.

\item[held-sample noise] Process noise of the NEF realization, the
zero-order hold of the noise sample $\wv_k$ of the reference model over
the step $kh \le t < (k+1)h$, so that the two systems are driven by the same
process noise sequence (Section~\ref{sec:models}).

\item[hyperbolic fixed point] Fixed point at which no eigenvalue of the
Jacobian has magnitude one~\cite[Definition~2.10, p.~50]{kuznetsov1998},
so that the stability follows from the linearization. Every tabulated
fixed point of the reference model other than the origin is hyperbolic
(Section~\ref{sec:fixed}).

\item[index of a fixed point] Integer $\iota(\rv^\ast)$ assigned to a fixed
point $\rv^\ast$ of the NEF realization, a zero of the vector field
$\mathbf{v}(\rv) = \rv - \Wm\,\ahatv(\rv)$. It is the degree of the map
$\mathbf{v}/\norm{\mathbf{v}}_2$ from a small sphere centered at $\rv^\ast$
to the unit sphere~\cite[Sec.~5, p.~27; Sec.~6, p.~32]{milnor1997}, and
$\iota(\rv^\ast) = \operatorname{sgn}\det\bigl(\Idm -
\hat{\Jm}(\rv^\ast)\bigr)$ where this determinant is not
zero~\cite[Lemma~4, p.~37]{milnor1997}. The completeness test of
Section~\ref{subsec:nef_fixed} is the check that
$\sum \iota(\rv^\ast) = 1$ over the fixed points of a census.

\item[instance] Network of the NEF realization built from one seed
(Section~\ref{sec:models}). The 20 instances of the paper have the same
connection weights and differ in the tuning curves of their neurons, so each
has its own static distortion and its own fixed points.

\item[irreducible] Property of a Markov chain that reaches, from every
state, every set of positive measure under some measure on the state
space with positive probability~\cite[Sec.~4.2.1, p.~89]{meyn1993}. One
such measure, the maximal irreducibility measure, gives positive
measure to every set that any of them does~\cite[Proposition~4.2.2,
p.~90]{meyn1993}; for the reference model it is equivalent to the
Lebesgue measure (Proposition~\ref{prop:harris}).

\item[Kolmogorov distance] Largest absolute difference between the
cumulative distribution functions of two probability distributions, the
statistic of the Kolmogorov-Smirnov test. It is used in
Section~\ref{sec:realization} for the spike noise against the Gaussian
distribution and in Section~\ref{subsec:dwell} for the dwells against the
geometric distribution.

\item[Langevin equation] Stochastic differential equation of a state
driven by a drift, a function of the state, and by a Brownian motion of
constant intensity~\cite[p.~74]{oeksendal1998}. Equation~\eqref{eq:langevin}
is the Langevin equation
of the reference model in its lag form, and Proposition~\ref{prop:euler}
identifies the model with its Euler-Maruyama discretization at the step
$h = \tau$.

\item[law of large numbers] Statement that the time average of a
function of the state over a run converges with probability one, from
every initial state, to the average of the function under the
stationary distribution~\cite[Eq.~(17.2), p.~415]{meyn1993}; it holds
for a positive Harris chain and every function whose magnitude has a
finite stationary average~\cite[Theorem~17.0.1, p.~416]{meyn1993}. The
basin occupancies of Section~\ref{sec:realization} rest on it for the
reference model.

\item[Lebesgue measure] Measure on the Borel sets of $\Rset^5$ whose
value at a set is the volume of the set. Proposition~\ref{prop:harris}
states that the sets the chain reaches from every state with positive
probability are the Borel sets of positive volume.

\item[left-right mirror] Exchange of unit 1 with unit 5 and of unit 2
with unit 4, the symmetry of the network between its left and right
sides. The image of a fixed point under it is a fixed point with the
same behavior and stability (Section~\ref{sec:fixed}).

\item[loop gain] Gain of the self-excitation loop of a unit, $a'(0)\,A$,
the product of the slope of the activation function at zero and the
self-excitation. Gattuso et al. set it to one (Section~\ref{sec:models}).

\item[Markov chain] Sequence of random states whose distribution after
each step is given by the transition kernel applied to the present
state, so that the finite-dimensional distributions of the sequence are
determined by the kernel and the initial distribution; time-homogeneous
when one kernel acts at every step~\cite[Sec.~3.4.1, Theorem~3.4.1,
p.~67]{meyn1993}. The reference model under a constant input is one
(Section~\ref{sec:ergodic}).

\item[minorization] Lower bound on the transition kernel from every
state of a set $C$ by a fixed multiple $\epsilon$ of one probability
measure $\eta$, $P(\xv, E) \ge \epsilon\,\eta(E)$ for every $\xv \in C$
and every Borel set $E$~\cite[Sec.~5.1.1, Eq.~(5.2), p.~105]{meyn1993},
so that from every state of $C$ the next state is drawn from $\eta$ with
probability at least $\epsilon$. For the reference model $C$ is the whole
state space (step~2 of the proof of Theorem~\ref{thm:ergodic}).

\item[multistability] Coexistence of two or more attractors in a
noise-free system~\cite[Glossary]{hancock2025}. The noise-free reference
model is multistable over the range of $\Ic$ swept
(Sections~\ref{sec:fixed} and~\ref{sec:conclusion}), and under the
process noise the state switches between the attractors.

\item[$n$-step transition law] Distribution of the state after $n$ steps
from a given initial state, written $P^n(\xv_0, \cdot)$
(Section~\ref{sec:ergodic}). Theorem~\ref{thm:ergodic} states its
convergence to the stationary distribution.

\item[positive Harris chain] Markov chain that is irreducible, returns
with probability one and infinitely often to every set of positive
irreducibility measure from every state of that set~\cite[Ch.~9,
p.~204]{meyn1993}, and has a stationary distribution~\cite[Sec.~10.1,
pp.~235 and~236]{meyn1993}. For the reference model the sets are the
Borel sets of positive volume and the return holds from every initial
state (Proposition~\ref{prop:harris}). The law of large numbers for the
time averages of Section~\ref{sec:ergodic} holds for such a chain.

\item[regime] Interval of the contralateral inhibition $\Ic$ over which
the noise-free reference model has one set of attractors. The sweep of
Section~\ref{sec:fixed} has three regimes, separated by a saddle-node and
a pitchfork bifurcation.

\item[saddle] Fixed point at which the Jacobian has at least one
eigenvalue above one and at least one below one, so that trajectories
approach it along some directions and leave it along
others~\cite[Glossary]{hancock2025} (Section~\ref{sec:fixed}). A
hyperbolic fixed point with this property is the hyperbolic saddle of
Kuznetsov~\cite[Definition~2.10, p.~50]{kuznetsov1998}; the definition
of the paper also admits eigenvalues equal to one, which the origin has.

\item[$\sigma$-algebra] Collection of sets of states that contains the
whole state space, the complement of each of its sets, and the union of
every sequence of its sets~\cite[Appendix~A.1, p.~363]{levin2017}. A
probability is defined for the members of a $\sigma$-algebra, and the
members are called events. The Borel $\sigma$-algebra
$\mathcal{B}(\Rset^5)$ of Section~\ref{sec:ergodic} is the smallest
$\sigma$-algebra that contains the open sets
of~$\Rset^5$~\cite[Example~A.2, p.~363]{levin2017}.

\item[small set] Set of states from each of which the $n_0$-step
transition law is bounded below by one fixed multiple of one probability
measure, a minorization~\cite[Sec.~3.3, Eq.~(8), p.~35]{roberts2004}. For the reference model the whole state space
is small with $n_0 = 1$ (step~2 of the proof of
Theorem~\ref{thm:ergodic}).

\item[spectral radius] Largest magnitude of the eigenvalues of a
matrix~\cite[Eq.~(7.1.1), p.~349]{golub2013}.
For the Jacobian of the noise-free reference model at a fixed point it is
the $\rho$ of Table~\ref{tab:fixed}, and the fixed point is an attractor
if $\rho < 1$ (Sections~\ref{sec:fixed} and~\ref{sec:ergodic}).

\item[spike noise] Fluctuation in time of the value decoded from the spike
trains of an ensemble about the value of its decoded function
(Section~\ref{sec:models}). It differs between two copies of the NEF
realization and sets the floor of their coupling distance
(Section~\ref{subsec:nef_coupling}).

\item[static distortion] Deterministic error of the decoded function of an
ensemble, which depends on the represented value and is fixed when the decoders
are computed (Section~\ref{sec:models}). It is fixed in each instance and
determines the fixed points of that instance.

\item[stationary distribution] Probability distribution invariant under the
transition kernel of a noise-driven system, defined in
Section~\ref{sec:ergodic}~\cite[Sec.~10.1.1, Eqs.~(10.3) and~(10.4), pp.~235 and~236]{meyn1993}. If the state is drawn from it, the state at any
later time has the same distribution. For the reference model the share of
the time that the state spends in a region converges to the probability of the
region under it, by the law of large numbers of Section~\ref{sec:ergodic}.

\item[stop-with-bias state] Asymmetric attractor of the reference model
at which the activity of the stop unit is above zero, so that the ground
speed and the angular rate are zero, while the left pair and the right pair
are
unequal. The asymmetry is latent until the activity of the stop unit
falls below zero (Section~\ref{sec:fixed}). The two stop-with-bias states
are images of each other under the left-right mirror.

\item[switching] Passage of the state of a noise-driven multistable
system from the basin of one attractor to the basin of another, driven
by the noise~\cite[p.~14]{hancock2025}. The mean time between switches is
reported in Section~\ref{subsec:dwell}.

\item[switching rate] Number of switches per second over a run, the reciprocal
of the mean time that the state remains in one basin
(Section~\ref{subsec:dwell}). The switching rates between individual attractors
are not measured (Section~\ref{sec:conclusion}).

\item[synchronous coupling] Two runs of one noise-driven system, called
copies, that start from different states and are driven by one shared
noise sequence. The distance between their states, the coupling distance,
decays at the rate at which the initial
state is forgotten (Section~\ref{subsec:rate}). In
Section~\ref{sec:realization} the coupling is applied to the NEF
realization.

\item[time-inhomogeneous] Property of a Markov chain whose transition
kernel changes from step to step; a chain with the same kernel at every
step is time-homogeneous~\cite[Notes to Chapter~1, pp.~18
and~19]{levin2017}. Under a varying input the reference model is
time-inhomogeneous and a stationary distribution is undefined (remark
after Theorem~\ref{thm:ergodic}).

\item[total variation distance] Distance between two probability
measures, the largest difference between the probabilities of one Borel
set under the two measures, over all Borel sets~\cite[Sec.~3.1,
p.~28]{roberts2004}, or, in the words of Levin and Peres, ``the maximum
difference between the probabilities assigned to a single event by the
two distributions''~\cite[Eq.~(4.1), p.~47]{levin2017}. The maximum
value of the total variation distance is one.
Theorem~\ref{thm:ergodic} states the convergence of the $n$-step
transition law to the stationary distribution in this distance.

\item[transition kernel] Function of the present state of a noise-driven
system whose value is the probability distribution of the state after a fixed
interval of time, defined in Section~\ref{sec:ergodic}~\cite[Sec.~3.4.1, p.~66]{meyn1993}. It is the counterpart
of the state transition function of a noise-free system. For the reference
model and the interval $h$, its value at a state is the Gaussian distribution
centered on the noise-free update of the state, with the covariance of the
process noise, as in~\eqref{eq:kernel}.

\item[tuning curve] Firing rate of a neuron as a function of the scalar that
its ensemble represents (Section~\ref{sec:models}).

\item[walk-and-turn state] Asymmetric attractor of the reference model
at which the activity of the stop unit is below zero and the left pair
and the right pair are unequal, so that the fly walks while turning to
one side (Section~\ref{sec:fixed}). The two walk-and-turn states are
images of each other under the left-right mirror, and the sign flip
carries each of them to a stop-with-bias state.

\item[Wasserstein distance] Distance between any two probability
distributions on one metric space, whatever their form, the smallest
mean distance between a random state drawn from the first distribution
and a random state drawn from the second, over all joint distributions
of the two states with these marginals~\cite[Sec.~2, Wasserstein metric, item~4]{gibbs2002}, equal to
the largest difference between the averages of one function of
Lipschitz constant one under the two
distributions~\cite[Sec.~2, Eq.~(3)]{gibbs2002}. In
Section~\ref{subsec:rate} the space is $\Rset^5$ with the Euclidean
distance, the two distributions are laws of the state after $n$ steps
from two initial states, and the synchronous coupling gives an upper
bound on their distance.

\end{list}
 \section*{Acknowledgment} In preparing this paper the authors collaborated with
Claude, an Artificial Intelligence (AI) model by Anthropic, in the versions
Claude Fable 5.1, Claude Fable 5.2, and Claude Opus 5.5, through the Claude
Science research assistant and Claude Code. The text of every section, the
Abstract, the proofs, and the Glossary of the Appendix were drafted partly by
the authors and partly by the AI model working under their direction. One of the
authors (B. Udrea) wrote the Python script of the five-ensemble Nengo network of
Section~\ref{sec:models}. The AI model wrote and ran the Python scripts of the
simulations and of the analysis, among them those that build the NEF realization
from that script, the Mathematica checks of the closed forms and identities, and
the code of the figures, and it transcribed the tables from the data files.
Gemini Carbon, an AI model by Google, reviewed drafts of the paper, prompted
checks of the decay rate, the census, and the dwell times, and proposed
wordings adopted in the title, the Abstract, and
Section~\ref{sec:realization}.
The authors reviewed and ruled every passage, number, and citation, and take
full responsibility for the paper.
 
\bibliographystyle{IEEEtran}
\bibliography{mcsoc2027_bstctl,references}

\end{document}